\documentclass{article}

\usepackage{genai4health_2026}

\usepackage{latexsym}
\usepackage[T1]{fontenc}
\usepackage[utf8]{inputenc}
\usepackage{microtype}
\usepackage{inconsolata}
\usepackage{url}
\usepackage{graphicx}
\usepackage{multirow}
\usepackage{booktabs}
\usepackage{subcaption}
\usepackage{tikz}
\usepackage{pgfplots}
\pgfplotsset{compat=1.18}
\usepackage{amsmath, amssymb}

\usepackage{enumitem}
\setlist{nosep}

\usepackage{hyperref}

\title{ATLAS: Agenda Tracking and Linking through\\ Adaptive Selection for Streaming Clinical Dialogues\\ under Bounded Context}

\author{%
  Kuk Jin Jang$^{1,*}$ \quad Jaewoo Kim$^{1,*}$ \quad Hyoungjun Kim$^{1}$ \\[2pt]
  \textbf{Kwangho Lee$^{1}$ \quad Gibae Son$^{1}$ \quad Hyun woo Kim$^{2}$} \\[4pt]
  $^{1}$Hongik University, Seoul, Republic of Korea \\
  $^{2}$Korea Electronics Technology Institute, Republic of Korea \\[2pt]
  {\footnotesize \texttt{jangkj@hongik.ac.kr} \quad \texttt{\{illectual, c211052, c111112, petergbson\}@g.hongik.ac.kr}} \\
  {\footnotesize \texttt{hwkim@keti.re.kr} \quad $^{*}$Equal contribution}
}

\begin{document}

\maketitle

\begin{abstract}
Clinical conversations contain multiple concerns and questions that emerge, recur, and may remain unresolved. We introduce \textbf{ATLAS} (\textbf{A}genda \textbf{T}racking and \textbf{L}inking through \textbf{A}daptive \textbf{S}election), a streaming framework that updates a structured agenda state from each utterance under bounded context. ATLAS extracts typed events, associates them with dynamic agendas, links open questions to exact answer utterances or abstains, and derives whether each agenda is unaddressed, addressed, or fully addressed. A confidence router accepts high-confidence NLI candidates, rejects low-confidence ones, and sends only uncertain cases to an LLM verifier. On held-out conversations, confidence routing reduces verifier calls by about 83\% at exact-link accuracy comparable to calling the verifier on every candidate, and the result holds on the test conversations that model selection never touched. Controlled synthetic conversations augment sparse agenda and unanswered-question patterns. A learned bounded context buffer matches unbounded retention at a small fraction of the tokens. These are component results on expert-created, role-played dialogues, and reliable end-to-end agenda tracking is not yet established.
\end{abstract}
 
\section{Introduction}

\begin{figure*}[t]
 \centering
 \begin{subfigure}[b]{0.42\textwidth}
 \centering
 \includegraphics[trim=6 6 6 6, clip, width=\linewidth]{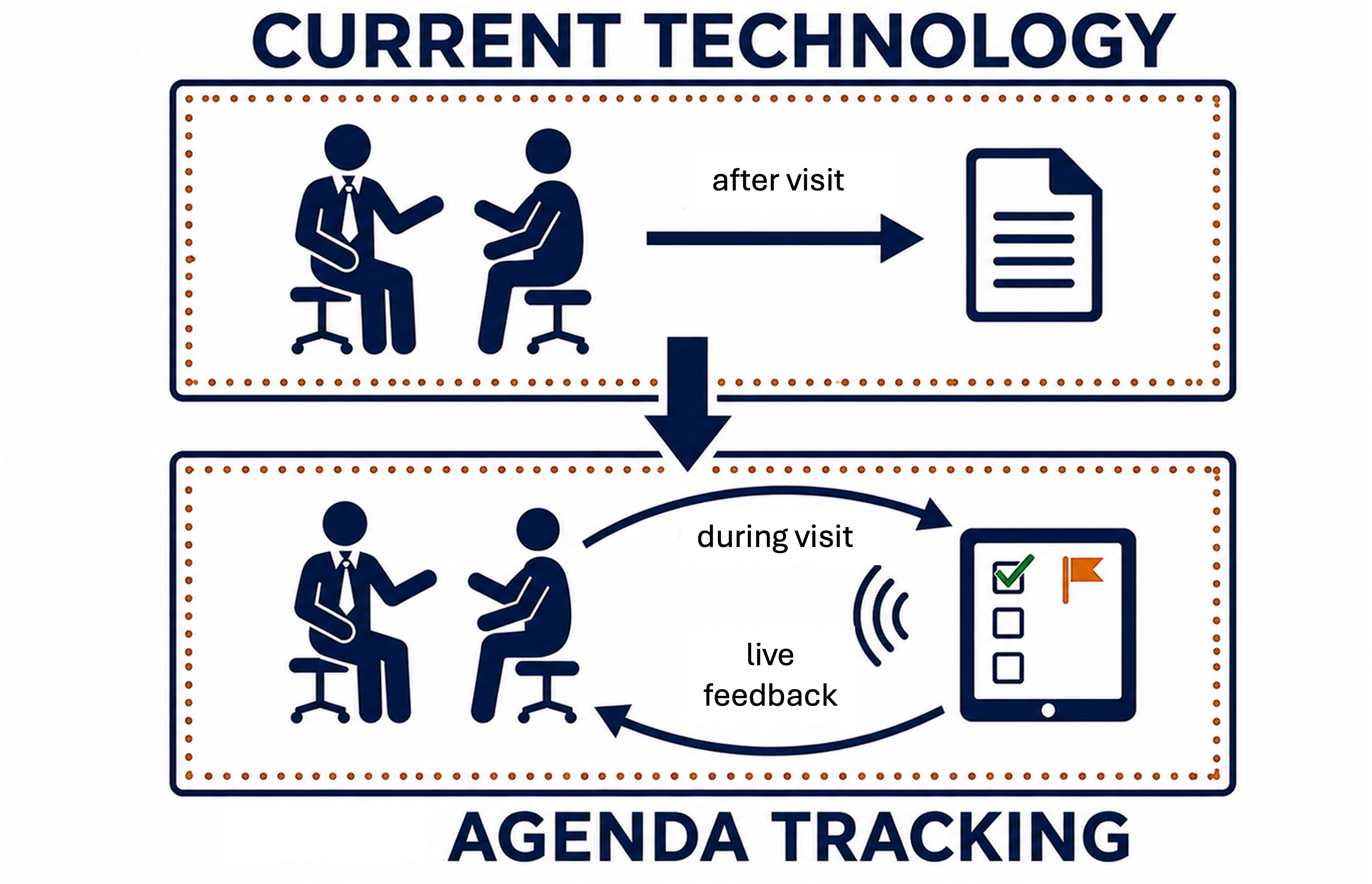}
 \caption{Motivation}
 \label{fig:motivation}
 \end{subfigure}\hfill
 \begin{subfigure}[b]{0.56\textwidth}
 \centering
 \includegraphics[width=\linewidth]{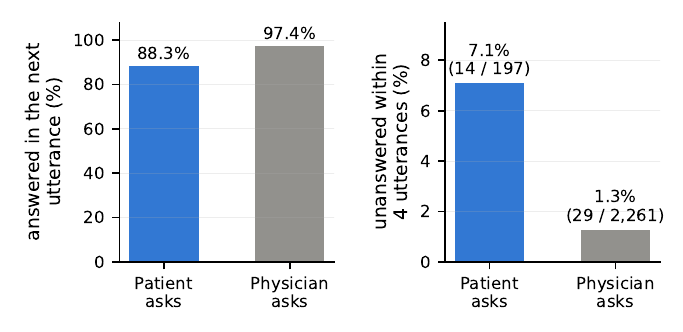}
 \caption{Response-time asymmetry}
 \label{fig:response-asymmetry}
 \end{subfigure}\\[3pt]
 \begin{subfigure}[b]{\textwidth}
 \centering
 \includegraphics[width=\linewidth]{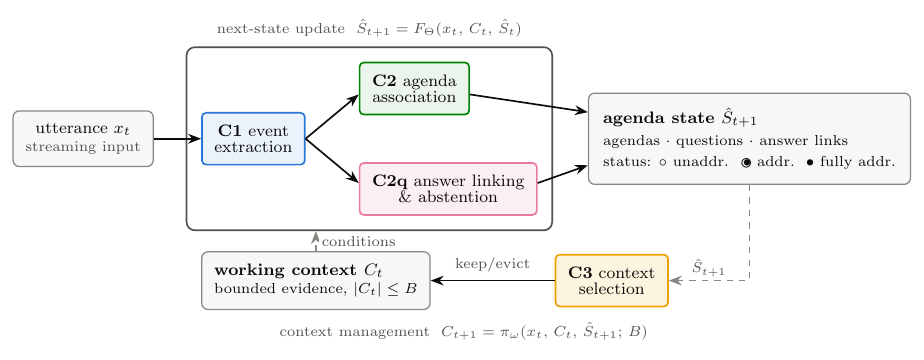}
 \caption{ATLAS overview}
 \label{fig:overview}
 \end{subfigure}
 \caption{(a) Real-time agenda tracking surfaces open concerns during the visit rather than as a post-visit note. (b) With lookahead-4 human annotations, physician questions are answered at the next utterance 97.4\% of the time, while patient questions are $5.5\times$ as likely to go unanswered within that window (7.1\% vs.\ 1.3\%), though most such questions are answered later in the encounter (Appendix~\ref{app:route-audit}). (c) Each utterance $x_t$ updates the agenda state $\hat{S}_t$, and a learned policy maintains the bounded working context $C_t$ (\S 3).}
 \label{fig:overview-asymmetry}
\end{figure*}

Conversational AI is moving from centralized deployments toward ambient systems that operate in the settings where conversations happen \citep{acmqueue2025edge}. Clinical medicine is a leading example. Ambient documentation systems already listen to the visit and generate clinical notes at deployment scale \citep{nejm2024ambient, jmir2025scribes}, yet their primary output is a clinical note rather than a live structured account of the encounter.
The clinical-communication literature identifies what such a system should track: \emph{agenda setting} (eliciting and organizing the patient's concerns) \citep{agendareview2024}. In practice, physicians redirect patient openings after roughly 23 seconds \citep{marvel1999soliciting}, and one observational study found agenda elicitation in only 36\% of encounters \citep{ospina2019eliciting}. A system that tracks the agenda in real time could support agenda setting during the visit itself~(Figure~\ref{fig:motivation}), and an earlier feasibility study showed that LLMs can detect agenda items as a visit unfolds, with accuracy that depends on the context they are given \citep{jang2025agenda}.

The encounter itself is structurally imbalanced: physicians open 89.3\% of agendas, and 98.7\% of their questions are answered within four utterances, while patient questions wait longer and are far more likely to go unanswered within that window (Figure~\ref{fig:response-asymmetry}). Patient questions are rare, and an unanswered one can fail silently, deflected by a counter-question, a backchannel, or a deferral, so neither party notices. A live system can fill this gap by tracking which concerns are open and whether each question was actually answered, not merely responded to.
The task is therefore not encounter summarization but \emph{live agenda-state tracking}: at every utterance, the system must (i) identify agenda-relevant events, (ii) decide whether each opens a new agenda or belongs to an existing one, (iii) link each answered question to the \emph{exact} answering utterance, (iv) abstain when no candidate answers it, (v) update every agenda's status, and (vi) retain only the context needed later.

These requirements are hard for conventional pipelines. Topical similarity is not answerhood, since a semantically close reply may defer the question, acknowledge it, or answer a different one. Agenda identities are open-world, so no fixed slot schema applies, and an answer may arrive several turns after its question. Retaining all context does not help, because models attend unreliably to long contexts \citep{liu2024lost}, and in our experiments retaining more context often hurts. Errors also propagate. An agenda opening missed at extraction blocks every later association and linking decision.

\looseness=-1 We introduce \textbf{ATLAS} (\textbf{A}genda \textbf{T}racking and \textbf{L}inking through \textbf{A}daptive \textbf{S}election), a streaming framework that treats clinical agenda understanding as structured \emph{next-state prediction}: at each turn, the agenda state is updated from the current utterance, the previous state, and a bounded working context (Figure~\ref{fig:overview}). This formulation differs from slot-based dialogue-state tracking: the state is hierarchical and open-world, and every intermediate state is scored as the visit unfolds (\S 3). An extraction stage identifies typed events, an association stage attaches them to dynamically created agendas, and a linking stage connects open questions to exact answer utterances or abstains. An NLI model settles the clear cases, and an LLM verifier is consulted only in an uncertain confidence band. A learned selection policy decides which condensed evidence stays in the working context. Each agenda's status (unaddressed, addressed, or fully addressed) is derived deterministically from recorded events and links, so every reported state is traceable. Our experiments show that selective verification and selective context, not scale, drive the component results, while end-to-end tracking remains limited by agenda-opening recall.
\paragraph{Contributions.}

\begin{enumerate}[leftmargin=2em, nosep]
 \item \textbf{Formulation:} online agenda tracking as structured next-state prediction over an open-world hierarchical state, scored at every intermediate turn, with the update coupled to a learned bounded context.
 \item \looseness=-1 \textbf{System:} a streaming pipeline with typed event extraction, dynamic agenda association, exact answer linking whose calibrated abstention sends only an uncertain band to an LLM verifier, and attention-supervised context selection.
 \item \textbf{Corpus:} 207 clinical conversations with corrected speaker attributions and reference labels for events, parent links, and exact answers or abstentions, plus separately evaluated synthetic augmentation.
\end{enumerate}
 
\section{Related Work}

\paragraph{Clinical agenda setting and ambient clinical intelligence.}
Agenda setting structures patients' concerns \citep{agendareview2024}, but patients' agendas are elicited inconsistently in practice \citep{marvel1999soliciting, ospina2019eliciting}. Ambient documentation has reached deployment scale \citep{nejm2024ambient, jmir2025scribes}, supported by dialogue corpora and synthetic generation \citep{yim2023acibench, wang2023notechat}, but its output is the clinical note. ATLAS instead maintains an online structured account during the encounter.

\paragraph{Dialogue-state tracking and answer linking.}
Task-oriented dialogue-state tracking maintains user goals over a predefined slot schema, recently zero-shot with LLMs \citep{fnctod2024, ldst2023}. Agenda identities are instead \emph{open-world}, and status is derived from the tracked state rather than stored in a slot (\S 3). Answerability research established no-answer detection over fixed reference texts and conversational dialogue \citep{rajpurkar2018squad2, choi2018quac}, with NLI models as answer verifiers \citep{williams2018mnli, chen2021nliverify}, but each decision is made once over a fixed text. Our linker operates online over standing questions, emits the exact answer-utterance identifier or abstains, and directs only an uncertain confidence band to an LLM verifier.

\paragraph{Context selection and memory management.}
KV-cache compression, prompt compression, and agent-memory systems manage long histories at the model and system levels \citep{xiao2024streamingllm, jiang2023llmlingua, packer2023memgpt}. Our context selector operates at the \emph{application} level, and our results (\S 7.4) show that a policy can keep the context that yields fluent summaries while evicting the rare evidence that later transitions depend on. An extended survey of each area appears in Appendix~\ref{app:extended-related}.
 
\section{Problem Formulation and Challenges}

\looseness=-1 Agenda tracking differs from task-oriented dialogue-state tracking (\S 2) in three ways. The state is \emph{open-world and hierarchical}: no slot schema exists, and every child attaches to a parent the tracker itself predicted. Prediction is \emph{streaming}: every intermediate state is scored, so a correct final state does not excuse a late opening or answer link. Finally, the transition is \emph{context-coupled}: inference at turn $t$ depends on what a learned bounded policy chose to remember, so tracking and context management cannot be optimized or evaluated separately.

\paragraph{Streaming next-state prediction.}

A clinical encounter arrives as a stream $D = (x_1, \ldots, x_T)$ of speaker-attributed utterances. ATLAS maintains two coupled objects across the stream. The first is a persistent structured agenda state, a two-level hierarchy over everything the conversation has raised,
\begin{equation}
 \hat{S}_t = \big(\mathcal{A}_t,\; \{(E_t(a),\, Q_t(a),\, R_t(a))\}_{a \in \mathcal{A}_t},\; G_t\big),
\end{equation}
where $\mathcal{A}_t$ is the open-world set of agendas opened by turn $t$, each agenda $a$ carries its typed events $E_t(a)$, its questions $Q_t(a)$, and its exact question-to-answer links $R_t(a) \subseteq Q_t(a) \times \{1, \ldots, t\}$, and $G_t$ holds global events attached to no agenda. Agendas are opened by \texttt{agenda\_item} events, and every other event type attaches to a parent agenda except \texttt{social\_history}, which is global. A question is never itself an agenda item, so linking its answer does not by itself resolve the parent concern. The second is a bounded working context $C_t$: the condensed textual evidence that the next model call is allowed to see. Each extracted event carries a one-sentence summary, and $C_t$ pools these summaries across all event types, so the typed split of the state does not partition the buffer. At every turn the system first updates the state,
\begin{equation}
 \hat{S}_{t+1} = F_\Theta(x_t, C_t, \hat{S}_t),
\end{equation}
and the context manager then decides what evidence the following update will condition on,
\begin{equation}
 C_{t+1} = \pi_\omega(x_t, C_t, \hat{S}_{t+1}; B).
\end{equation}
 The budget $B$ is nominal at summary boundaries: eviction triggers once the buffer exceeds $B$, and retained summaries are kept whole (\S 4.4). The two objects fail differently: errors in the agenda state are wrong or missing links, while errors in the working context are evictions of evidence a future transition depends on.

\looseness=-1 A fixed deterministic operator $\psi$ constructs states from annotated events and their annotated parent and answer links, inducing the reference trajectory $S^{*}_t = \psi(E^{*}_{\leq t})$ over the annotation record $E^{*}_{\leq t}$. Reference states are therefore never annotated separately, and comparing the two trajectories isolates the errors of the learned components. Each predicted transition is scored against $S^{*}_{t+1}$ as the stream advances, so an error at turn $t$ propagates into all later states.

\paragraph{Typed event extraction.}

Each utterance is converted into zero or more typed events, $\hat{E}_t = f_\theta(x_t, C_t, \hat{S}_t)$, over six types: \texttt{agenda\_item}, \texttt{question}, \texttt{detail}, \texttt{medication}, \texttt{social\_history}, and \texttt{follow\_up}. An event records its type, its source utterance index, and a one-sentence summary, so it is at once a structured entry for the state and the condensed text that enters the working context. Extraction is multi-label: a single utterance can carry several distinct events.

\paragraph{Agenda association and state construction.}

\looseness=-1 Each extracted event must be attached to an agenda, $\alpha_t(e) \in \mathcal{A}_t \cup \{\textsc{New}, \textsc{Global}\}$. Since agenda identities are open-world, association subsumes four decisions: opening a new agenda, selecting the parent among existing ones, revisiting a dormant agenda, and merging apparent duplicates.

\paragraph{Exact answer-utterance linking and abstention.}

\looseness=-1 For each open question $q$, the candidates $\mathcal{U}_t(q)$ are the opposite-speaker utterances among the next $K$ utterances, set empirically at the elbow of the annotated answer-position distribution (\S 7.3). The window does for linking what the budget $B$ does for context. It makes the streaming decision finite, because without it a question can never be declared unanswered while the encounter is still running. A question with no accepted link once the $K$-utterance window passes resolves to unanswered during the visit, at the price that answers beyond the window are unlinkable by construction (\S 7.3, Appendix~\ref{app:route-audit}). The linker returns an exact answer utterance $\hat{u}(q) \in \mathcal{U}_t(q)$ or abstains ($\hat{u}(q) = \varnothing$), and a question counts as answered exactly when such a link exists. A returned link is what populates the state's link component: it is recorded as $(q, j) \in R_{t+1}(a)$, where $x_j = \hat{u}(q)$ and $a$ is the question's parent agenda. A question therefore stays pending for at most $K$ utterances, and the per-turn update $F_\Theta$ commits each linking decision as the candidate arrives (\S 4.3).
Abstention is a required output. Some patient questions receive no answer within the window, and a smaller set receives none anywhere in the encounter (\S 7.3). Unanswered physician questions typically draw replies that are topically adjacent but off target (\S 9). The linker must therefore be able to predict that no candidate answers $q$.

\paragraph{Agenda-status semantics.}

Status is derived from the state rather than predicted. An agenda is \emph{addressed} once any evidence of engagement exists and \emph{fully addressed} when every associated question has an answer link, giving $z_t(a) \in \{\textsc{Unaddressed}, \textsc{Addressed}, \textsc{FullyAddressed}\}$ (formal definition in Appendix~\ref{app:status-semantics}).
 
\section{The ATLAS Framework}

\looseness=-1 ATLAS realizes the transition of \S 3 with four components (Figure~\ref{fig:overview}). C1 extracts typed events from each utterance. C2 associates them with dynamically created agendas and maintains the persistent agenda state. C2q resolves each open question to an exact answer utterance or an abstention. Together they implement the state update $F_\Theta$. C3 implements the context policy $\pi_\omega$ (\S 4.4).
\subsection{C1: Typed event extraction}
\looseness=-1 C1 (Agenda\_LLM) converts each utterance into a set of typed events in a single pass over the stream. Its input is a pipe-delimited buffer of its own previous summaries (\texttt{[Context]}) and the current speaker-prefixed \texttt{[Utterance]}, never the raw transcript of earlier turns. This instantiates $f_\theta(x_t, C_t, \hat{S}_t)$ of \S 3, with the state entering through the retained summaries.
The output is multi-label: an utterance may carry several typed events (\S 3), and \texttt{irrelevant} marks utterances without clinical content.
 
\subsection{C2: Agenda construction and association}
C2 (\texttt{State\_Tracker}) organizes the C1 event stream into agenda nodes, one per clinical topic.
For an incoming topic, C2 first checks existing nodes for a case-insensitive name match.
Failing that, it merges the topic with the node whose embedding cosine similarity is above $0.85$.
If neither match applies, C2 creates a new node.

\looseness=-1 C2 links each question, detail, medication, or follow-up event to a parent topic in three steps.
It first checks for a \textbf{same-utterance match}.
If that fails, it applies a \textbf{semantic match} when similarity is above $0.25$.
If both fail, it uses an \textbf{active-agenda fallback} to the most recently active topic.
Each node also carries an internal state (\emph{mentioned}, \emph{discussed}, \emph{resolved}) used only as a runtime diagnostic, distinct from the reported agenda statuses of \S 3.
Social-history events are stored separately and are not linked to a topic.
Exact tie-breaking, activation, fallback, and internal-state scoring rules are in Appendix~\ref{app:c2-extended}.
 
\subsection{C2q: Candidate retrieval and edge scoring}
\begin{figure}[t]
\centering
\includegraphics[width=0.53\columnwidth]{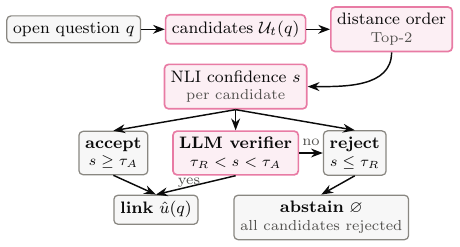}\hfill
\includegraphics[width=0.465\columnwidth]{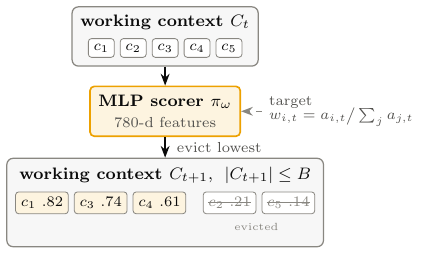}
\caption{C2q confidence router (left, \S 4.3) and C3 context selection (right, \S 4.4).}
\label{fig:components}
\end{figure}
\textbf{Candidates:} When C1 emits a question, the system registers it as open. Its candidates are the bounded set of \S 3 with lookahead $K = 4$. The linker selects one as the answer or abstains, never generating or paraphrasing an answer. Links are recorded at the utterance level, and short replies stay eligible without an extracted event, so a direct answer is never lost to a failed extraction. Candidates are ordered by dialogue distance with the nearest two retained (Top-2).

\noindent\textbf{Confidence router:} The router (Figure~\ref{fig:components}) treats answerhood as an entailment decision rather than a similarity threshold. Scoring every question--candidate pair with a large model is too expensive for online use, so an NLI cross-encoder first assigns a confidence score $s$ to each retained candidate. A candidate with $s \geq \tau_A = 0.75$ is accepted directly. A candidate with $s \leq \tau_R = 0.10$ is rejected. Only candidates in the uncertain band $\tau_R < s < \tau_A$ are passed to the C1 (Agenda\_LLM) verifier. A question is reported as unanswered if all its candidates are rejected. Candidates are resolved one at a time in distance order (Appendix~\ref{app:c2q-extended}).

\noindent\textbf{Pending-question lifecycle:} Linking is causal even though candidates lie after the question. A question opens as pending at the turn C1 emits it, and each later utterance is offered to every pending question before being examined for new ones, so a question never links to itself. An opposite-speaker utterance within distance $K$ is routed at the moment it arrives by the rule above. Acceptance records the link and closes the question, and a recorded link is never revised. A question closes as unanswered when its second eligible candidate is rejected, when distance $K$ passes without an acceptance, or when the conversation ends first.

\subsection{C3: Attention-supervised MLP policy}

C3 (\texttt{Context\_Manager}) maintains, under a fixed token budget, the buffer of earlier C1 summaries that C1 conditions on. When the buffer exceeds the budget,
C3 scores each buffered source summary and
evicts the lowest-scoring ones until the buffer fits within the budget. It selects among existing summaries and never
generates or rewrites them. The budget is nominal at the summary boundary: a single retained summary longer than $B$ tokens is kept whole rather than truncated, so the buffer can briefly exceed $B$ (overrun bounds in Appendix~\ref{app:extended-results}).

\paragraph{Pairwise features and MLP scorer.}
\looseness=-1 Each source--target pair is represented by frozen embeddings of the two summaries together with auxiliary features covering position, recency, speaker, length, medical-entity count, and event type, and a small MLP assigns the pair a scalar score (architecture and feature details in Appendix~\ref{app:implementation}). C3 scores only prior buffered summaries against the current-step output, which is never itself evicted.

\paragraph{Attention-derived training targets.}
\looseness=-1 For each source summary $c_i \in C_t$, the training target is derived from the attention that C1 assigns to it while generating the current target summary $y_t$: the aggregate attention contribution $a_{i,t}$ is normalized across the buffered summaries as $w_{i,t}=a_{i,t}/\sum_{j\in C_t}a_{j,t}$ and converted into a within-timestep percentile rank, so the target represents each summary's relative utilization and trains the MLP scorer (aggregation details in Appendix~\ref{app:c3-supervision}).
  
\section{Dataset and Annotation}

\subsection{Dialogue corpus}
\looseness=-1 The corpus comprises 207 standardized clinical conversations derived from ACI-BENCH \citep{yim2023acibench}. Relative to the source transcripts, it corrects speaker-attribution errors (which corrupt opposite-speaker candidate retrieval) and adds an annotation layer for the agenda-setting task. ACI-BENCH encounters are expert-created and role-played clinician--patient conversations rather than recordings of real visits, so the behavioural patterns reported here and in \S 9 describe these constructed dialogues.

Across the corpus's 11{,}478 utterances, agenda openings are sparse (403 \texttt{agenda\_item} labels, about two per conversation), so a missed opening is costly. The question set is heavily skewed by speaker role (2{,}261 physician versus 197 patient questions), which is why the two roles are evaluated separately. Patient questions carry human reference labels. The physician reference set is complete for answerability, but its unanswered subset is preliminary. Splits and further statistics appear in \S 6 and Appendix~\ref{app:corpus-stats}.

\paragraph{Annotation pipeline.}
\looseness=-1 Annotations are produced in a two-stage teacher--validate loop driven by Gemini~3.1 Flash Lite, with the reference clinical note as the primary annotation criterion. A 10\% second pass accepts 92.1\% of 1{,}197 sampled utterances. Rejected annotations were corrected by hand, and three human annotators then validated the whole corpus. The three-annotator agreement study, teacher-versus-reference comparison, schema, guidelines, and statistics are in Appendices~\ref{app:annotation} and \ref{app:corpus-stats}.
 
\subsection{Annotation layers and synthetic data}
\looseness=-1 Each conversation carries six aligned annotation layers: utterance-level event types, one-sentence event summaries, agenda identifiers with parent links, open questions, exact answer-utterance identifiers or explicit no-answer labels, and derived agenda statuses. The layers mirror the pipeline, supporting both component-wise evaluation and the end-to-end error analysis. Status is derived from details and answer links rather than labeled independently (\S 3).
Controlled synthetic generation covers rare patterns (implicit and multi-utterance answers, topically similar non-answers, unanswered questions) for augmentation, stress testing, and ablation only, never the human-annotated denominator. Since the human corpus contains zero utterance-level \texttt{question\_unanswered} labels (the unanswered questions of \S 7.3 come from the separate answer-link layer), a constrained pipeline generates three implicit non-answer mechanisms across the 100 synthetic conversations, with automated validation (Appendix~\ref{app:corpus-stats}).
  
\section{Experimental Setup}

\paragraph{Data splits and evaluation protocol.}
\looseness=-1 All separation is at conversation level over the 207 encounter families, split 67/20/120 into train/validation/test. C1 extraction is evaluated over the pooled validation and test utterances ($n = 7{,}735$). The C1-v3 verifier was trained on the 67 training conversations, so all reported C2q results use the remaining 140, under a protocol frozen before scoring: fold-external cross-fitted NLI scores, human-annotated question roots, distance-order Top-2 candidates, and thresholds fixed in advance (split integrity and full protocol in Appendix~\ref{app:extended-results}).

\paragraph{C1 training configuration.}
\looseness=-1 C1 fine-tunes Llama-3.2-3B-Instruct~\citep{metaai2024llama32} with 4-bit QLoRA~\citep{dettmers2023qlora}, with learning rate $2\times10^{-4}$ and rank 16 selected by validation macro-F1 (Figure~\ref{fig:c1-sweep}, appendix). Training combines the 67 real training conversations with 100 synthetic conversations, expanded to 16{,}436 examples (full recipe in Appendix~\ref{app:implementation}).

\paragraph{Evaluation modes.}
Each results subsection isolates one source of error. C1 extraction is scored intrinsically over the pooled evaluation utterances (\S 7.1). C2 and C2q are evaluated \emph{reference-fed}, taking annotated events and question roots as input to separate association and linking from extraction errors (\S 7.2, \S 7.3). C3 compares the learned policy against FIFO, sliding-window, random, attention-based, and unlimited-buffer conditions at budgets 64, 100, 128, and 256 on the 120 test conversations with C1 fixed (\S 7.4, with training details in Appendix~\ref{app:c3-experiment}). The end-to-end error analysis crosses C1 input (reference vs.\ predicted) with context (\emph{full}, no eviction, vs.\ \emph{bounded} at budget 64), and the integrated run executes the full pipeline at budget 64 (\S 7.5).

\paragraph{Runs, statistics, and metrics.}
\looseness=-1 Each reported result comes from a single run with fixed seeds. Routing and context-policy comparisons use conversation-cluster bootstrap CIs and paired significance tests (protocol in Appendices~\ref{app:c2q-extended} and \ref{app:c3-extended}). C1 is scored by macro-F1 over the seven event classes. C2 is scored by agenda-opening recall and exact parent-link accuracy. C2q reports balanced answerability accuracy, exact answer-utterance accuracy over answered questions, unanswered recall, and the number of verifier calls. C3 reports ROUGE and BERTScore against machine-generated reference summaries, Agenda Completeness (the fraction of annotated agenda items that at least one retained summary matches at BERTScore F1 above 0.85), and per-type detection F1 with their macro average. End-to-end status macro-F1 is a diagnostic over the agenda nodes whose status is determinate under all conditions. Full definitions are in Appendix~\ref{app:eval-metrics}.
 
\section{Results}

\subsection{C1: zero-shot to fine-tuned extraction}

\looseness=-1 Zero-shot prompting is not a viable extractor: macro-F1 is only 0.212 (7-class), with the worst failures on the classes the tracker depends on most. Fine-tuning closes most of this gap, reaching 0.717 (training trajectory in Table~\ref{tab:c1-generations} and Figure~\ref{fig:c1-zeroshot}, appendix, and summary quality in Appendix~\ref{app:extended-results}).

\subsection{Agenda opening and association (C2)}

\looseness=-1 To isolate C2, we feed it the reference events instead of C1 outputs. Exact parent-ID accuracy is 0.896 on the 4{,}190 child events with a non-null annotated parent (all 207 conversations). The merging, semantic-search, and fallback mechanisms account for the gain over a base tracker, at the cost of over-linking children with no annotated parent (Appendix~\ref{app:c2-extended}). The predicted-C1 integrated run, an end-to-end diagnostic, recovers 193 of 403 annotated agendas, 175 with zero opening delay (Figure~\ref{fig:c2-opening-linking}, appendix).

\subsection{C2q: exact linking and answerability}\label{sec:c2q-results}

Table~\ref{tab:c2q-routing-ablation} reports the frozen four-way comparison on the 140 non-training conversations. The C1-v3 verifier was trained on the excluded 67 training conversations. NLI scores are cross-fitted by encounter family, and \S 8 examines what the verifier contributes.
Length routing shares the same judges as confidence routing but dispatches by reply form: a short affirmative or negative reply is sent to the C1-v3 verifier, and every other reply is accepted when its NLI score reaches $\tau_A$.

\textbf{Lookahead.} Most answers occur within one utterance after the question. Increasing the physician lookahead from 2 to 4 captures answers to 28 additional questions, and wider windows add few more. We therefore use $K = 4$ as the elbow.

\begin{table}[t]
\centering
\small
\setlength{\tabcolsep}{5pt}
\caption{Held-out C2q routing comparison on 140 non-training conversations (distance-order Top-2, fixed band $(0.10,0.75)$).}
\label{tab:c2q-routing-ablation}
\begin{tabular}{lccccc}
\toprule
Route & Bal.\ acc. & Exact ID & Ans.\ rec. & Unans.\ rec. & Calls \\
\midrule
\multicolumn{6}{l}{\emph{Patient questions} ($n = 95$, 6 unanswered)} \\
NLI only &.737 &.640 &.640 &.833 & 0 \\
Verifier only &.755 & \textbf{.798} & \textbf{.843} &.667 & 118 \\
Length routing & \textbf{.803} &.607 &.607 & \textbf{1.000} & 19 \\
Confidence routing &.727 &.775 &.787 &.667 & 20 \\
\midrule
\multicolumn{6}{l}{\emph{Physician questions} ($n = 1{,}219$, 16 unanswered)} \\
NLI only &.655 &.695 &.747 &.563 & 0 \\
Verifier only &.680 &.796 &.860 &.500 & 1{,}475 \\
Length routing & \textbf{.704} &.728 &.782 & \textbf{.625} & 542 \\
Confidence routing &.683 & \textbf{.812} & \textbf{.866} &.500 & 255 \\
\bottomrule
\end{tabular}
\end{table}

\looseness=-1 On the held-out split, length routing gives the highest balanced accuracy for both roles, but by abstaining aggressively at a steep exact-ID cost (Table~\ref{tab:c2q-routing-ablation}). Since exact, verifiable answer links are the task's target output (\S 3), we adopt confidence routing as the primary operating point: the best physician and near-best patient exact-ID accuracy at 17--20\% of the verifier-only calls. The statistics support this choice: the length-routing balanced-accuracy lead is not significant, confidence routing is more often correct per question than length routing (Holm-adjusted $p \leq 0.0079$ in both roles), and its exact-ID gap to verifier-only is not significant. Length routing's lead is also brittle to answer phrasing: an N=10 rephrasing pilot that holds the questions, candidate order, and reference links fixed drops it from 1.000 to 0.700, while confidence routing moves 0.040.

\textbf{Untouched test split and abstention denominators.} The 140 held-out conversations include the 20 validation conversations that were used to select the C1 model. We therefore also score the 120 test conversations that model selection never touched. Exact-ID accuracy is unchanged there, at 0.775 for patient questions ($n = 85$) and 0.812 for physician questions ($n = 1{,}024$), with 19 and 215 verifier calls (Table~\ref{tab:c2q-test120}, appendix). Balanced accuracy there is 0.694 and 0.683, and unanswered recall is 0.600 (3 of 5) and 0.500 (8 of 16). The unanswered denominators on the held-out split are small: 6 patient and 16 physician questions, of which confidence routing falsely accepts 2 and 8. The 43-question analyses in Appendix~\ref{app:route-audit} draw on the full corpus and are not an independent confirmation of these rates, so unanswered recall should be read as preliminary.

\textbf{Retention and band selection.} Validation-selected bands do not consistently improve on the fixed band, and the threshold sweep trades answerability, exact linking, and verifier cost against one another, so we keep the fixed band (route accounting in Appendix~\ref{app:route-audit}).

\subsection{C3 context-policy comparison}
\label{sec:c3-context-comparison}

\begin{table}[t]
\begin{minipage}[t]{0.41\textwidth}
\centering
\footnotesize
\setlength{\tabcolsep}{3pt}
\caption{Comparison of learned context selection and no eviction. Sum.\ is the mean of the four summary-similarity metrics, AC is Agenda Completeness, and TypeF1 is the mean of the five detection-oriented F1 metrics.}
\label{tab:c3_context_comparison}
\begin{tabular}{lrrrr}
\toprule
Setting
& Tokens
& Sum.
& AC
& TypeF1 \\
\midrule
Learned-64
& 54.8
& 0.6784
& \textbf{0.5186}
& \textbf{0.6301} \\
Learned-256
& 247.5
& \textbf{0.6852}
& 0.4809
& 0.6166 \\
No eviction
& 413.5
& 0.6833
& 0.4787
& 0.6180 \\
\bottomrule
\end{tabular}
\end{minipage}\hfill
\begin{minipage}[t]{0.58\textwidth}
\centering
\footnotesize
\setlength{\tabcolsep}{3pt}
\caption{End-to-end error analysis on 140 held-out conversations. Status macro-F1 is diagnostic only (column definitions and caveats in Appendix~\ref{app:extended-results}).}
\label{tab:endtoend}
\begin{tabular}{lccccc}
\toprule
Condition & Status & Link & First & Pat. & Phys. \\
\midrule
Reference C1 (full $=$ bounded) & 0.276 & 0.789 & 0.938 & 0.727 & 0.683 \\
Predicted C1, full & 0.152 & 0.309 & 0.575 & 0.341 & 0.422 \\
Predicted C1, bounded & 0.148 & 0.352 & 0.647 & 0.419 & 0.483 \\
\bottomrule
\end{tabular}
\end{minipage}
\end{table}

\paragraph{Unlimited context and larger budgets.}
The no-eviction condition retains the most tokens yet scores the lowest Agenda Completeness of all 21 conditions, with summary similarity below the learned policy at $B=256$ (Table~\ref{tab:c3_context_comparison}). Its other detection scores are mixed rather than uniformly worse, so the consistent cost of unlimited retention falls on agenda completeness. The budget sweep shows the same pattern: from 64 to 256 tokens every strategy improves all four summary-similarity metrics while Agenda Item F1 and the six-metric agenda aggregate decline. More context helps summarization, interferes with agenda detection, and guarantees nothing over selective retention.

\paragraph{Policy comparison.} At $B=64$ the learned policy achieves the highest score on six of the ten primary metrics, including all four summary-similarity metrics, Agenda Completeness, and Detail F1 (Table~\ref{tab:c3_full_results}), though heuristic policies stay stronger on several detection metrics. At $B=256$, Sliding uses 33.37\% fewer final-buffer tokens than FIFO while outperforming it on six of the ten primary metrics (Appendix~\ref{app:c3-extended}). Which summaries are retained matters more than filling the available budget. Paired conversation-level bootstrap intervals with Holm-corrected Wilcoxon tests find no significant learned-versus-FIFO difference on any of the ten metrics at $B = 64$ or $B = 256$ (macro-F1 difference $-0.005$, 95\% CI $[-0.013, +0.002]$ at 64, Table~\ref{tab:c3-paired}, appendix). The supported claim is that the learned 64-token buffer matches no-eviction at about 13\% of the tokens, not that learned selection beats the heuristics on detection.

\subsection{End-to-end agenda status}

Table~\ref{tab:endtoend} reports the end-to-end error analysis. The reference-fed full and bounded rows are identical by construction. Two findings stand out. First, swapping reference C1 events for predicted ones collapses parent linking and status F1, and the attribution analysis (\S 9) traces these errors chiefly to missed agenda openings. Second, under predicted C1 the bounded 64-token context improves four of five metrics over the full buffer despite similar status macro-F1, suggesting that context selection filters extractor noise.
At budget 64, the learned policy leads six policies in detection macro-F1 across all 207 conversations (0.465 vs.\ 0.462--0.464, C2q excluded), using 85.4\% fewer tokens than no eviction (54.7 vs. 374.2). A 10-conversation profile averaged 1.51~s per utterance (p95 3.16~s). C1 used 94.2\% of measured time, and C2q verifier calls cost 382~ms versus 24~ms for NLI, making the 83\% reduction in \S 7.3 operationally meaningful. Once an agenda is opened, extraction recall is the remaining bottleneck. 
\section{Ablation and Analysis}

\paragraph{Verifier routing and candidate ordering.}
\looseness=-1 Every reference answer is present in the distance-order Top-2 candidate sets (89/89 patient and 1{,}203/1{,}203 physician), so the remaining errors arise from routing, answerhood, and exact-utterance selection rather than candidate coverage (Appendices~\ref{app:c2q-extended} and \ref{app:route-audit}).

\paragraph{Hindsight versus attention supervision in C3.}
\label{sec:c3-policy-variant}
\looseness=-1 
On a 120-conversation test set with C1 fixed, we compare BERT-396, supervised by binary BERTScore-0.75 hindsight labels, with Attn-780, supervised by within-timestep attention percentile ranks. Attn-780 achieves higher scores on all ten primary metrics at budgets 64, 100, and 128, and retains an advantage on eight metrics at budget 256. The advantage under tighter budgets suggests semantic similarity to future summaries is an incomplete proxy for the context C1 actually uses. This compares complete policies, since the input representation (source-only versus pairwise) and the supervision change together, so it does not isolate the supervision signal. Details are in Appendix~\ref{app:c3-supervision}.

\paragraph{Answer-removal analysis.}
As a sensitivity analysis of standalone LLM verification, GPT-5.5 and Claude Opus 4.8 are evaluated as sole selectors. Both find the reference answer when it is present (97.4--97.7\%), but after the answer utterance is removed they still select another utterance in 16--19\% of physician windows, consistent with prior abstention evaluations \citep{madhusudhan2025abstention,lavi2026unanswerability} (Table~\ref{tab:answer-removal-analysis}, Appendix~\ref{app:answer-removal}). A stronger verifier alone therefore does not solve abstention, which supports confining verification to the uncertain band.

\section{Discussion}

Online clinical agenda tracking is a structured next-state prediction problem, and the end-to-end analysis (\S 7.5) shows where it fails: with reference extraction, 79\% of status errors trace to answer linking, and with the real extractor, 81--84\% trace to missed agenda openings, so improving opening recall would reduce the most errors.

\paragraph{Selective verification and selective context.}

\looseness=-1 On the held-out split, no single route dominates every endpoint. Length routing abstains best but at a steep exact-link cost, and its lead vanishes under rephrasing. The confidence band therefore provides an accuracy--cost operating point, not a universal optimum, and a stronger verifier alone is not a substitute for abstention. Context selection shows the same pattern: more context does not help, and under a noisy extractor bounded selection beats the full buffer. Summary quality and agenda coverage diverge across policies, which motivates selection signals that encode agenda structure (\S 7.3--\S 7.5, \S 8).

\paragraph{Patient--provider conversation dynamics.}

\looseness=-1 Our annotations quantify patterns the clinical-communication literature has described qualitatively, and the failure modes are asymmetric: when a physician's question fails, the patient has usually \emph{tried}, replying topically adjacent but off-target (15 of 29 reviewed non-answers, versus 3 of 14 patient-side). When a patient's question fails, the physician has usually \emph{not} tried, deflecting rather than answering. Physician questions largely resolve themselves, so an agenda tracker is most useful for protecting the patient's side, where reliable abstention matters most. The full analysis and caveats appear in Appendix~\ref{app:dynamics}.

\paragraph{Limitations.}
All experiments use a single corpus derived from ACI-BENCH, because real clinical conversations are rarely recorded and difficult to share \citep{yim2023acibench}. Its dialogues are expert-created and role-played, so the conversational patterns we report are those of constructed encounters, and generalization across specialties, institutions, and visit types is untested. The labeled unanswered-question set is thin, with 14 patient and 29 physician questions corpus-wide. Two annotation choices also matter. The guidelines admit content absent from the clinical note only when it is clinically relevant, so agenda openings never documented in the note may be under-annotated. Agenda openings are also the class on which annotators agreed least ($\kappa = 0.534$), so part of the opening-recall deficit may be label noise rather than extractor error. The synthetic conversations are generated by a language model and were not reviewed by clinicians. On the evaluation side (Appendix~\ref{app:extended-results}), the end-to-end status F1 is an error-propagation analysis over a 144-node subset rather than a fixed-population per-turn benchmark. C2q cannot see answers beyond its four-utterance window, and significance testing covers only the routing and context-policy comparisons.

\paragraph{Deployment risks.}
ATLAS is a documentation-support aid, not a clinical decision system. An unanswered flag is window-relative. Ten of the 14 patient questions labeled unanswered are answered later in the encounter, so a live system would alert on delayed answers as well as missed ones. The foreseeable harms are alert fatigue and over-reliance on tracked status in place of clinician judgment. On-device execution keeps transcripts local, but deployment would require prospective evaluation with clinicians, alert thresholds calibrated to the visit, and an interface that exposes the linked utterance behind every status so that clinicians can verify it.
 
\section{Conclusion}

\looseness=-1 ATLAS models clinical agenda understanding as a streaming transition over a persistent structured state under a bounded working context. On the 140 conversations outside verifier training, confidence routing reaches 0.775 patient and 0.812 physician exact-link accuracy while reducing verifier calls by about 83\% relative to verifier-only, and a learned 64-token context matches unbounded retention at about 13\% of the tokens. The same accuracies hold on the 120 test conversations that model selection never touched. These are component results obtained with reference-fed inputs. The integrated tracker recovers 193 of 403 agenda openings, so reliable end-to-end tracking is not yet established, and agenda-opening recall is the bottleneck to close first. Future work includes a fixed-population, per-turn evaluation of the integrated tracker, broader annotation of unanswered questions, and deployment on live recorded encounters.
 \label{end:content}

\section*{Acknowledgments}
This work was supported by Institute of Information \& communications Technology Planning \& Evaluation (IITP) grant funded by the Korea government(MSIT) (RS-2025-25457342, Development of scale-out cloud that interconnects micro data centers). We thank Sameer Bhatti, Sydney Pugh, and Kevin B. Johnson, our collaborators on the earlier feasibility study of real-time agenda setting \citep{jang2025agenda} that motivated this work.

\section*{Disclosure of AI Use}
Large language model tools assisted with editing and manuscript preparation. AI systems used in the pipeline and evaluation are documented where they appear. The authors remain fully responsible for all content.

\appendix
\section{Extended Related Work}
\label{app:extended-related}

\paragraph{Clinical dialogue resources and note generation.}
Beyond the corpora cited in the main text, doctor--patient dialogue resources include mock consultations \citep{korfiatis2022primock} and clinical summarization benchmarks \citep{benabacha2023mtsdialog}; a taxonomy of clinician agenda-setting questions quantifies their behavioral effects in routine encounters \citep{taxonomy2023agenda}; agenda-aware meeting summarization tracks a \emph{known} agenda \citep{agendaaware2025}. Deployment evidence for ambient documentation includes a large cohort study of a commercial system \citep{dax2024cohort}. Note generation from complex clinical conversations is an active line, including prompt-tuned summarization of encounter dialogues \citep{encounter2024} and pipelines targeting complex multi-topic visits \citep{clinicalnote2024}.

\paragraph{Dialogue-state tracking and meeting understanding.}
Natural-language state summarization offers an interpretable alternative to slot filling \citep{dstsumm2025}, and meeting-understanding work extracts action items from long transcripts, including with regularized context modeling \citep{actionitem2023, actiondetect2023}. LLM-based trackers span function calling \citep{fnctod2024} and instruction-driven prompting \citep{ldst2023}. Relative to slot filling, open-world agenda construction is closer to incremental event extraction and coreference: the state must support creation, revisiting, and merging over the whole encounter, and its status semantics are derived deterministically from its contents rather than predicted.

\paragraph{Answerability and verification.}
Conversational QA with unanswerable questions is benchmarked in CoQA \citep{reddy2019coqa}; contradiction signals have been used to improve QA reliability \citep{contradiction2022qa}; and dialogue-act modeling \citep{stolcke2000dialogue} underlies early work on question--answer pair extraction from multi-party meeting speech, including non-adjacent pairs \citep{kathol2008qa}. Unlike one-shot answerability against a fixed passage, a standing question in a live encounter may be resolved several turns after it is asked, and the exact-utterance requirement further distinguishes answer \emph{linking} from binary answerability classification.

\paragraph{Context compression and agent memory.}
KV-cache compression spans streaming attention sinks \citep{xiao2024streamingllm}, heavy-hitter retention \citep{zhang2023h2o}, and learned eviction \citep{learning2evict2026}; further techniques include landmark tokens \citep{mohtashami2023landmark}, importance-persistence-based retention \citep{liu2023scissorhands}, dynamic context pruning \citep{anagnostidis2023dynamic}, and observation-window selection \citep{li2024snapkv}; gist tokens compress prompts into reusable prefixes \citep{mu2023gist}. Memory-augmented architectures include compressive transformers and recursive summarization \citep{rae2020compressive, wang2023recursive}, $k$NN-augmented memorizing transformers \citep{wu2022memorizing}, recurrent memory transformers \citep{bulatov2022rmt}, and interactive-reading agents that navigate a memory tree \citep{chen2023memwalker}. LLM-agent memory systems beyond those cited in the main text include self-controlled memory \citep{scm2023}, memo-structured chat memory \citep{lu2023memochat}, production-oriented scalable long-term memory \citep{mem0_2025}, and multi-agent memory \citep{mirix2025}. C3's selection problem echoes classical cache replacement, with ``future utility'' as task-specific state preservation rather than access frequency \citep{belady1966study}.

\section{Supplementary Figures}
\label{app:supp-figs}

\begin{figure}[t]
\centering
\begin{tikzpicture}
\begin{axis}[
 width=\columnwidth,
 height=0.60\columnwidth,
 xlabel={Synthetic conversations in training},
 ylabel={8-class macro-F1},
 xmin=-5, xmax=205,
 ymin=0.49, ymax=0.58,
 xtick={0,50,100,150,200},
 ytick={0.50,0.52,0.54,0.56,0.58},
 tick label style={font=\scriptsize},
 label style={font=\small},
 grid=major,
 grid style={draw=black!12},
 axis line style={draw=black!60},
 tick style={draw=black!60},
 legend style={font=\scriptsize,draw=none,fill=none,
 at={(0.98,0.02)},anchor=south east},
 clip=false
]
\addplot[draw=none,fill=blue!8,forget plot]
 coordinates {(100,0.541) (205,0.541) (205,0.568) (100,0.568)}
 \closedcycle;
\addplot[orange!85!black,semithick,domain=0:205,samples=100]
 {0.55297 - 0.05097*exp(-x/32)};
\addlegendentry{Descriptive trend}
\addplot[only marks,mark=*,mark size=1.7pt,blue!70!black]
 coordinates {(0,0.502) (100,0.567830) (125,0.542260)
 (150,0.564636) (175,0.541205) (200,0.548931)};
\addlegendentry{Measured runs}
\node[anchor=east,font=\scriptsize,text=orange!70!black]
 at (axis cs:200,0.555) {$\Delta\mathrm{F1}/\Delta N \to 0$};
\node[anchor=south,font=\scriptsize,text=black!60]
 at (axis cs:153,0.568) {observed 100--200 range};
\end{axis}
\end{tikzpicture}
\caption{C1 synthetic-data scaling on the fixed 1{,}070-row validation set. Dots show measured 8-class macro-F1; the orange line is a descriptive saturation guide, not a fitted scaling law. The no-synthetic point is the existing C1-v2 reference, whereas 100--200 use cumulative C1-v3 synthetic data. Beyond 100 conversations, no run exceeds the 0.568 score at 100.}
\label{fig:c1-synthetic-saturation}
\end{figure}
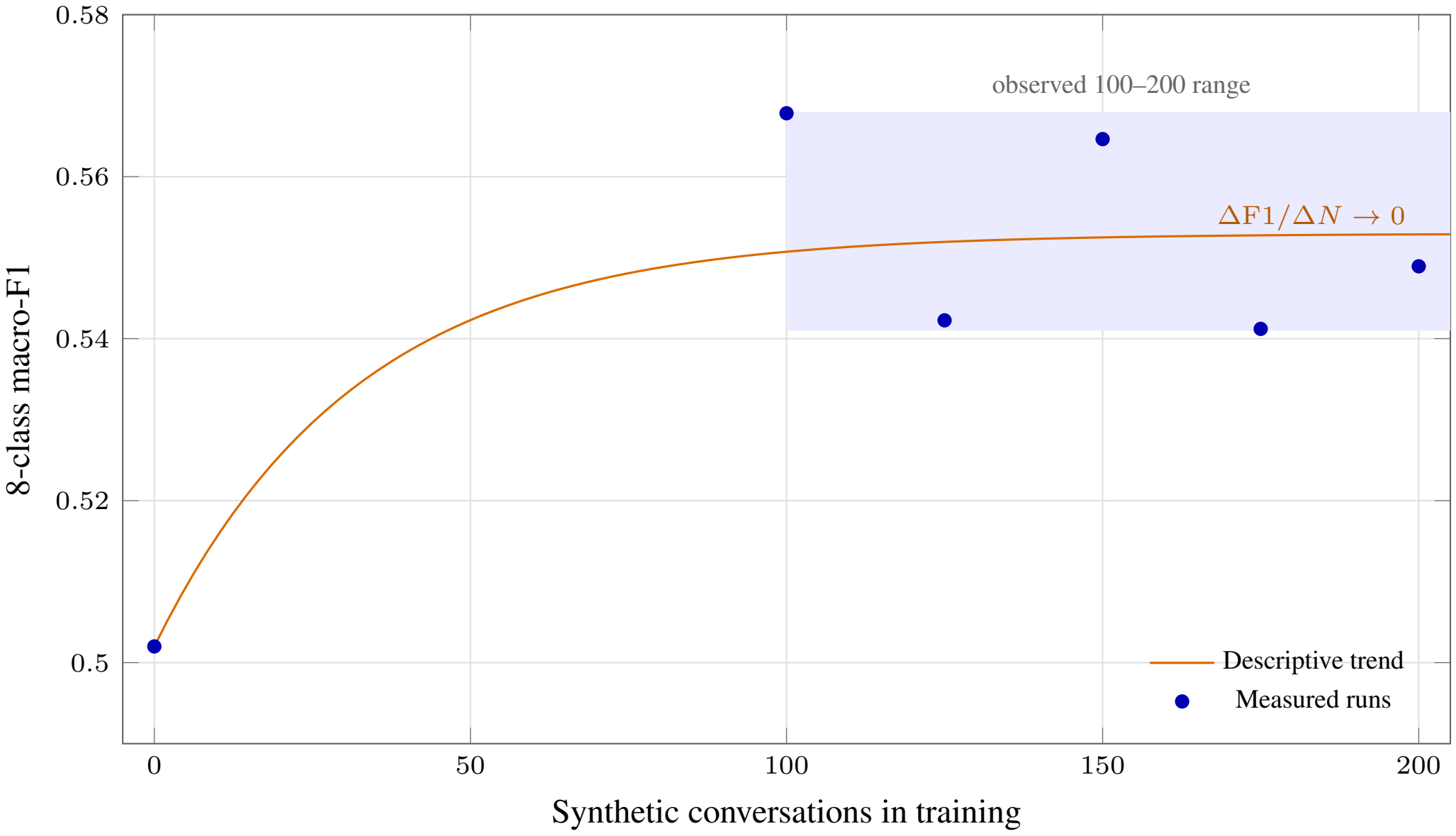

\begin{figure}[t]
 \centering
 \includegraphics[width=0.92\columnwidth]{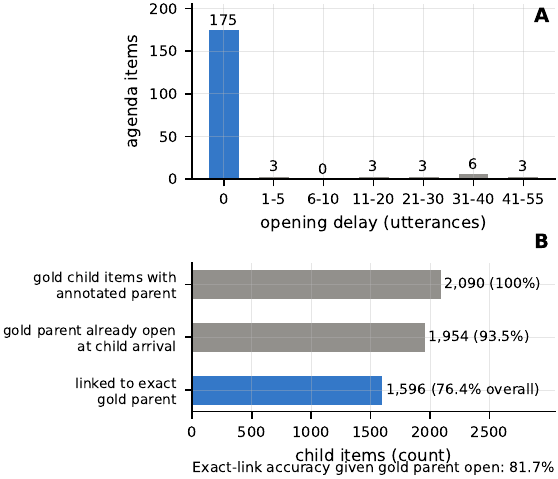}
 \caption{C2 agenda tracking. (A) Opening delay for the 193 annotated agendas the tracker opens: 175 (91\%) open with zero delay; the failure mode is no opening, not late opening. (B) Linking over 2{,}090 annotated child items with a labeled parent: the annotated parent is open at child arrival for 1{,}954 (93.5\%), and 1{,}596 are linked to it exactly (76.4\% overall; 81.7\% given parent open).}
 \label{fig:c2-opening-linking}
\end{figure}

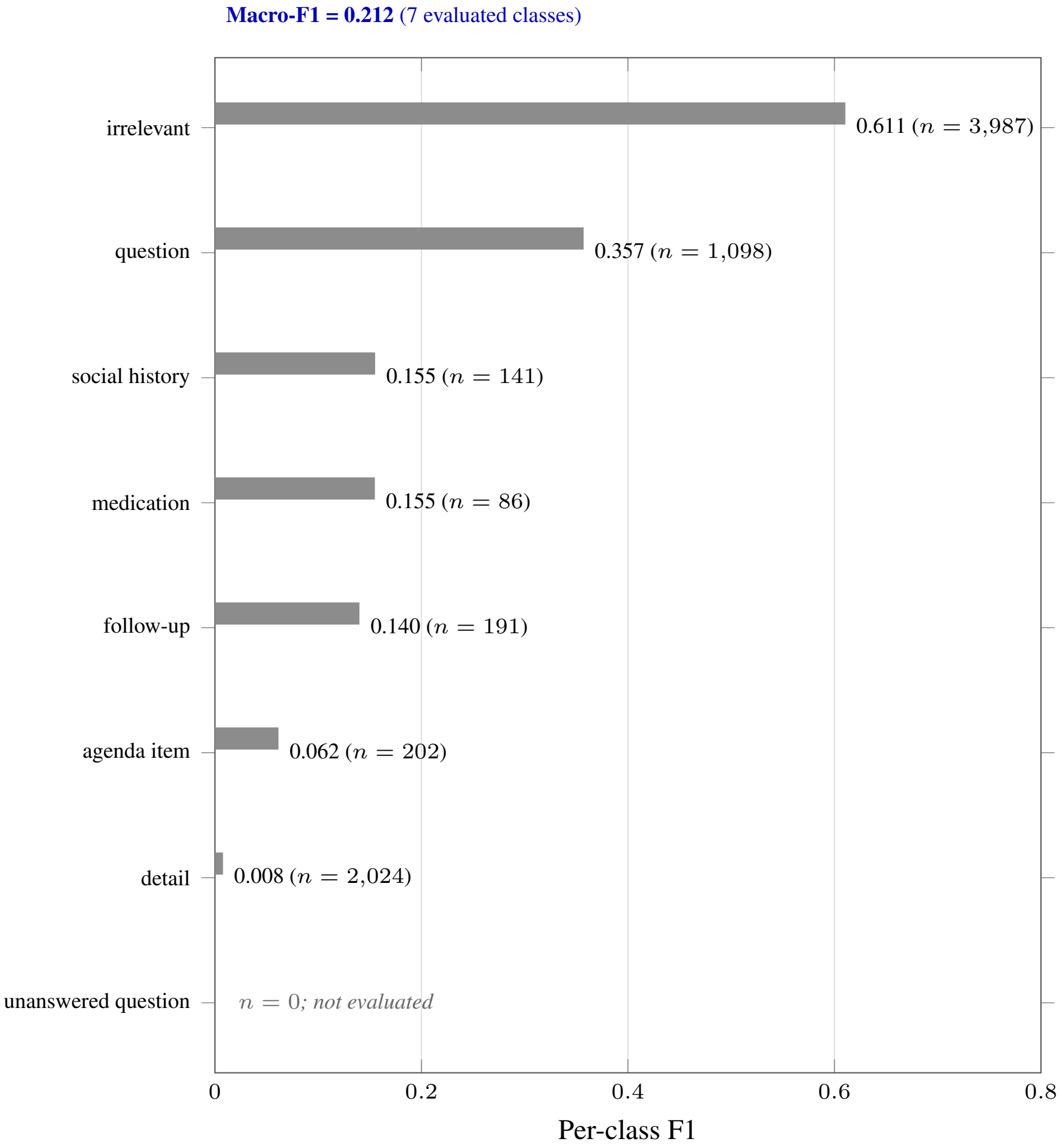
\begin{figure}[t]
 \centering
 \begin{tikzpicture}
 \begin{axis}[
 xbar,
 width=0.77\columnwidth,
 height=0.92\columnwidth,
 xmin=0, xmax=0.80,
 xtick={0,0.2,0.4,0.6,0.8},
 xlabel={Per-class F1},
 symbolic y coords={question_unanswered,detail,agenda_item,follow_up,medication,social_history,question,irrelevant},
 ytick=data,
 yticklabels={unanswered question,detail,agenda item,follow-up,medication,social history,question,irrelevant},
 y tick label style={font=\scriptsize},
 x tick label style={font=\scriptsize},
 label style={font=\small},
 xmajorgrids=true,
 grid style={draw=black!12},
 axis line style={draw=black!65},
 tick style={draw=black!65},
 enlarge y limits=0.08,
 clip=false
 ]
 \addplot[fill=black!45,draw=none,bar width=7pt,forget plot]
 coordinates {(0,question_unanswered) (0.007820,detail)
 (0.061538,agenda_item) (0.139959,follow_up)
 (0.154889,medication) (0.155146,social_history)
 (0.357054,question) (0.610547,irrelevant)};
 \node[anchor=south west,font=\scriptsize,text=blue!70!black]
 at (rel axis cs:0,1.02) {\textbf{Macro-F1 = 0.212} (7 evaluated classes)};
 \node[anchor=west,font=\scriptsize,text=black!60]
 at (axis cs:0.012,question_unanswered) {\emph{$n=0$; not evaluated}};
 \node[anchor=west,font=\scriptsize] at (axis cs:0.007820,detail) {0.008 ($n=2{,}024$)};
 \node[anchor=west,font=\scriptsize] at (axis cs:0.061538,agenda_item) {0.062 ($n=202$)};
 \node[anchor=west,font=\scriptsize] at (axis cs:0.139959,follow_up) {0.140 ($n=191$)};
 \node[anchor=west,font=\scriptsize] at (axis cs:0.154889,medication) {0.155 ($n=86$)};
 \node[anchor=west,font=\scriptsize] at (axis cs:0.155146,social_history) {0.155 ($n=141$)};
 \node[anchor=west,font=\scriptsize] at (axis cs:0.357054,question) {0.357 ($n=1{,}098$)};
 \node[anchor=west,font=\scriptsize] at (axis cs:0.610547,irrelevant) {0.611 ($n=3{,}987$)};
 \end{axis}
 \end{tikzpicture}
 \caption{Zero-shot C1 performance by type on the pooled evaluation utterances ($n=7{,}735$). Bars show per-class F1, with class support in parentheses. The displayed macro-F1 averages the seven evaluated classes (0.212). The evaluation set contains no \texttt{question\_unanswered} examples; if this unsupported class is counted as F1=0, the eight-class mean is 0.186. Zero-shot prompting is particularly weak on \texttt{agenda\_item} (0.062) and \texttt{detail} (0.008).}
 \label{fig:c1-zeroshot}
\end{figure}

\begin{figure}[t]
 \centering
 \includegraphics[width=0.95\columnwidth]{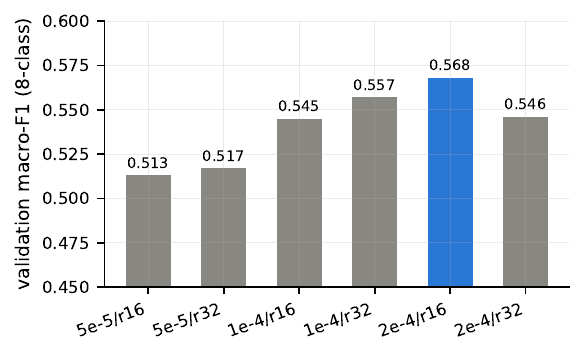}
 \caption{C1 hyperparameter sweep: learning rate $\times$ LoRA rank, four epochs with per-epoch checkpoints (seed 42), selected by validation macro-F1. The chosen configuration is $2\times10^{-4}$/r16.}
 \label{fig:c1-sweep}
\end{figure}

This appendix collects the supplementary figures referenced from the main text: the synthetic-data saturation sweep (Figure~\ref{fig:c1-synthetic-saturation}), C2 opening and linking (Figure~\ref{fig:c2-opening-linking}), zero-shot C1 per-class performance (Figure~\ref{fig:c1-zeroshot}), and the C1 hyperparameter sweep (Figure~\ref{fig:c1-sweep}).

\section{Annotation Schema and Guidelines}
\label{app:annotation}

Annotation proceeds in a two-stage teacher--validate loop (\S 5.1). In the \emph{batch} stage the teacher model (Gemini~3.1 Flash Lite) receives the full transcript together with the reference clinical note and the chief-complaint metadata, and returns per-utterance structured annotations; in the \emph{validate} stage a second pass samples 10\% of annotated utterances and accepts or rejects each entry, recording the cause of every rejection.

Each annotated utterance carries a \texttt{detail\_list} of one or more entries. Every entry specifies a \emph{type} from the seven-label schema (\texttt{agenda\_item}, \texttt{question}, \texttt{detail}, \texttt{medication}, \texttt{social\_history}, \texttt{follow\_up}, \texttt{question\_unanswered}) and a one-sentence \emph{summary} that resolves pronouns and implicit references; in evaluation mode an \texttt{eval\_only} block adds the linked agenda identifier, first-mention flag, resolution status, and SOAP-aligned clinical category (\S 5.1). The reference clinical note is the primary annotation criterion: content documented in the note must be annotated, content absent from it may be excluded, and all clinically relevant questions are captured regardless of note coverage. A single utterance may carry multiple entries of \emph{different} types (an \texttt{agenda\_item} plus a \texttt{question} when a topic transition co-occurs with an inquiry), while multiple pieces of information of the same type merge into one summary. \texttt{question\_unanswered} is reserved for questions that receive no substantive clinical response anywhere in the encounter. The human annotators never assign this utterance-level label. For human questions, unanswered status is instead derived from the evaluation-pass answer links: a question with no linked answer utterance within the frozen lookahead-4 window is labeled unanswered, a window-level notion distinct by design from the encounter-wide schema label (the 43 questions of Appendix~\ref{app:route-audit}). Utterance-level \texttt{question\_unanswered} exemplars come only from the controlled synthetic generation of \S 5.2. Teacher annotations were validated by a second-pass review of a 10\% random sample (\S 5.1): of 1{,}197 sampled utterances, 1{,}103 (92.1\%) were accepted, and the 94 rejected utterances carried 100 faulty entries, all corrected manually. Over the 100 entries, the rejection causes split into note-only content (32\%), misinterpretation (30\%), wrong-line reference (13\%), speaker error (11\%), type classification (8\%), and information omission (6\%). The note determines which conversation content must be annotated and never supplies content itself. An annotation drawn from the note without support in the conversation is an error, the note-only category above. The full guideline document, per-type examples, and prompt templates ship with the dataset release.

\paragraph{Annotation agreement.} Three annotators independently labeled the same 500 utterances from 10 conversations (two per split, stratified for class coverage) with the utterance-level type scheme (six clinical types plus \texttt{irrelevant}, \texttt{question\_unanswered} excluded), and all statistics are computed before adjudication. Per-label fixed-marginal Fleiss' $\kappa$ is 0.844 (\texttt{question}), 0.790 (\texttt{irrelevant}), 0.703 (\texttt{detail}), 0.640 (\texttt{follow\_up}), 0.534 (\texttt{agenda\_item}), 0.531 (\texttt{medication}), and 0.439 (\texttt{social\_history}). All three annotators assign the identical seven-label vector on 61.8\% of utterances (309/500), pairwise exact agreement is 68.8--73.4\%, and the unweighted macro Fleiss' $\kappa$ of 0.640 is a supplemental summary, since label prevalence differs widely across classes. Agreement is highest on questions and relevance and lowest on the sparse classes, including agenda openings, the class the extractor finds hardest (\S 7.1). The sample is stratified for class coverage, so observed label prevalence is not corpus-representative. Separately, comparing the teacher annotations against the corrected human reference over all 207 conversations finds differences confined to 12 conversations (490 utterances). Within those conversations the differences are largely wholesale, consistent with source-transcript corrections applied after teacher annotation, such as speaker-role swaps that flip speaker-dependent labels, rather than distributed label disagreement. The remaining 195 conversations show no differences.

\section{Corpus Annotation Statistics and Synthetic Generation Details}
\label{app:corpus-stats}

Beyond the counts reported in \S 5.1: the three held-out test sets contain 2{,}091 / 2{,}232 / 2{,}342 utterances; the curated corpus carries 6{,}325 detail-list entries; 58.5\% of agenda nodes carry a follow-up; and multi-label utterances occur, up to a social-history event plus three agenda items in a single utterance. The first-pass annotation distribution contains 6{,}408 entries, including 423 \texttt{agenda\_item} labels; the reported evaluations instead use the separate evaluation-pass annotations, which contain 403 agenda items, 2{,}261 physician questions, and 197 patient questions.

\paragraph{Unanswered-question generation.}
The constrained generation pipeline (\S 5.2) targets three implicit non-answer mechanisms, distributed approximately equally across the 100 synthetic conversations (5{,}478 utterances):
\begin{enumerate}[label=(\alph*)]
\item \textbf{ignore}: minimal filler acknowledgement followed by a new clinical question ($n{=}35$),
\item \textbf{counter-question}: an unrelated question replacing the answer ($n{=}33$), and
\item \textbf{topic-shift}: a pivot to a different recommendation ($n{=}32$).
\end{enumerate}
Each conversation undergoes automated validation enforcing 44 forbidden deferral phrases, speaker-alternation repair, keyword-overlap checks confirming the question remains unanswered until the final turn, and positional constraints (target index sampled uniformly from the 20th--80th percentile of conversation length to prevent early clustering). Failed conversations are regenerated up to three times; IDs are assigned only upon success to guarantee contiguous numbering. The resulting conversations are annotated with the same batch prompt used for the human-annotated set, followed by a post-processing step that verifies the designed unanswered utterance carries the correct label. These checks are structural: they verify surface constraints and label placement, not the clinical plausibility or semantic correctness of the generated dialogue, which no blinded clinical review has assessed. Table~\ref{tab:synth-annot} reports the resulting annotation distribution.

\begin{table}[t]
 \centering\small
 \caption{Annotation type distribution of the 100 synthetic
 unanswered-question conversations
 ($N_{\text{utt}}{=}5{,}478$, $N_{\text{ann}}{=}4{,}355$).}
 \label{tab:synth-annot}
 \begin{tabular}{@{}lrr@{}}
 \toprule
 \textbf{Label type} & \textbf{Count} & \textbf{\%} \\
 \midrule
 question & 1\,776 & 40.8 \\
 detail & 1\,586 & 36.4 \\
 follow\_up & 290 & 6.7 \\
 agenda\_item & 286 & 6.6 \\
 social\_history & 191 & 4.4 \\
 question\_unanswered & 118 & 2.7 \\
 medication & 108 & 2.5 \\
 \bottomrule
 \end{tabular}
 \\[2pt]
 \raggedright\footnotesize\textit{Note:} Percentages may not sum to 100\% due to rounding.
\end{table}

\section{Synthetic Unanswered-Question Data Quality}
\label{app:synthetic-quality}

We compare the 100 synthetic unanswered-question conversations (ST) against the 67 ACI-BENCH training conversations (D2N), themselves expert-created, role-played encounters, to verify that the augmentation corpus is structurally and clinically plausible.

\begin{figure}[t]
 \centering
 \begin{minipage}[b]{0.48\textwidth}
 \centering
 \includegraphics[width=\textwidth]{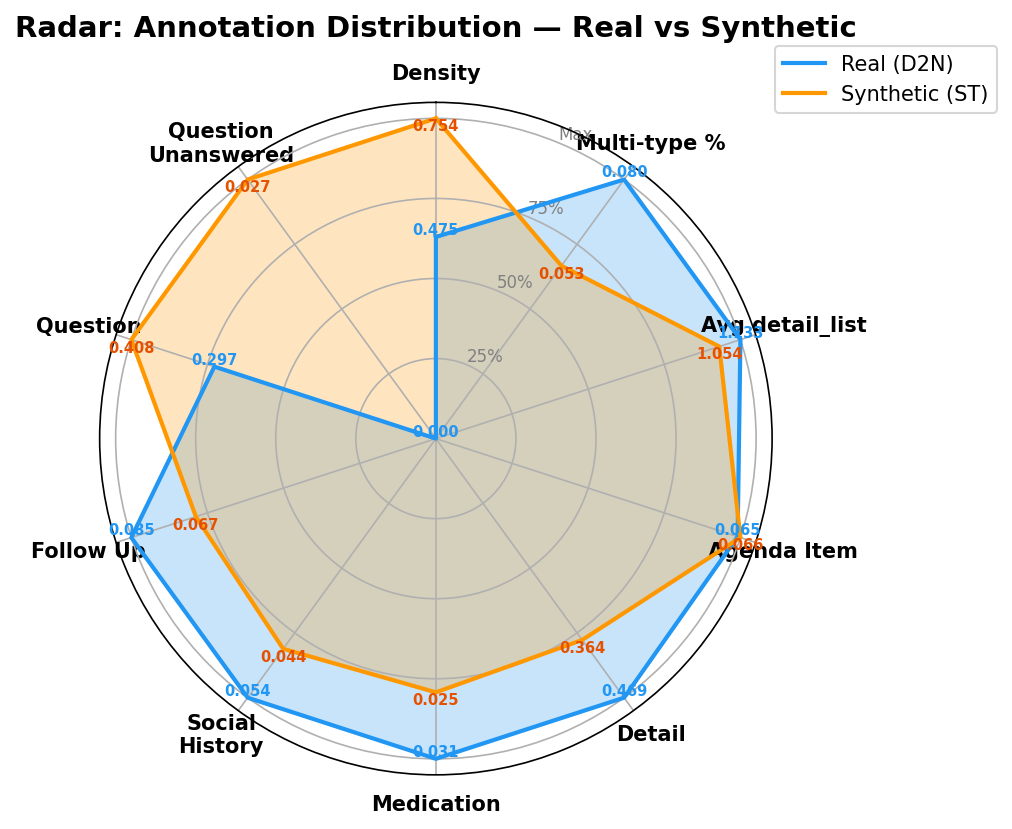}
 (a) Annotation distribution radar
 \end{minipage}
 \hfill
 \begin{minipage}[b]{0.48\textwidth}
 \centering
 \includegraphics[width=\textwidth]{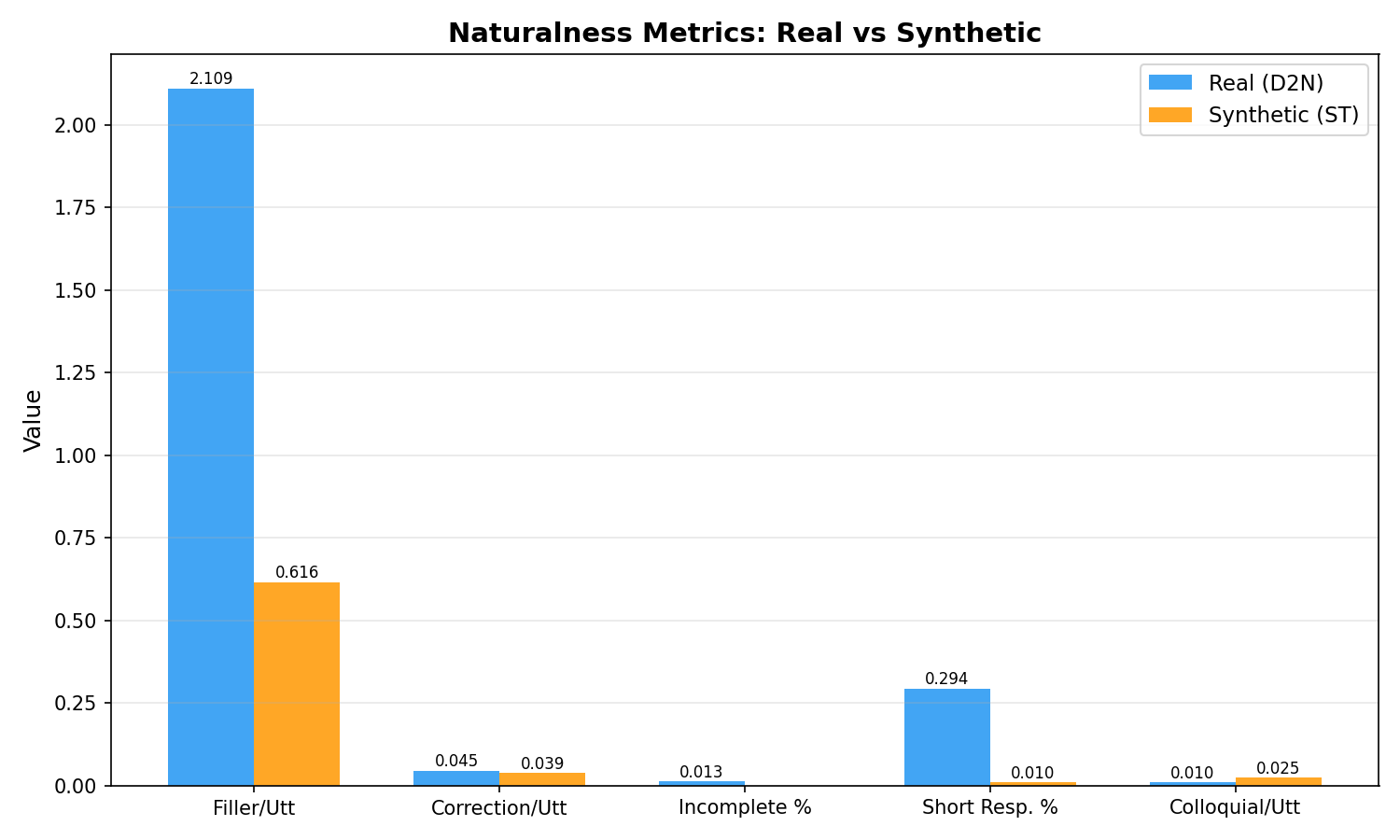}
 (b) Naturalness metrics
 \end{minipage}
 \begin{minipage}[b]{0.48\textwidth}
 \centering
 \includegraphics[width=\textwidth]{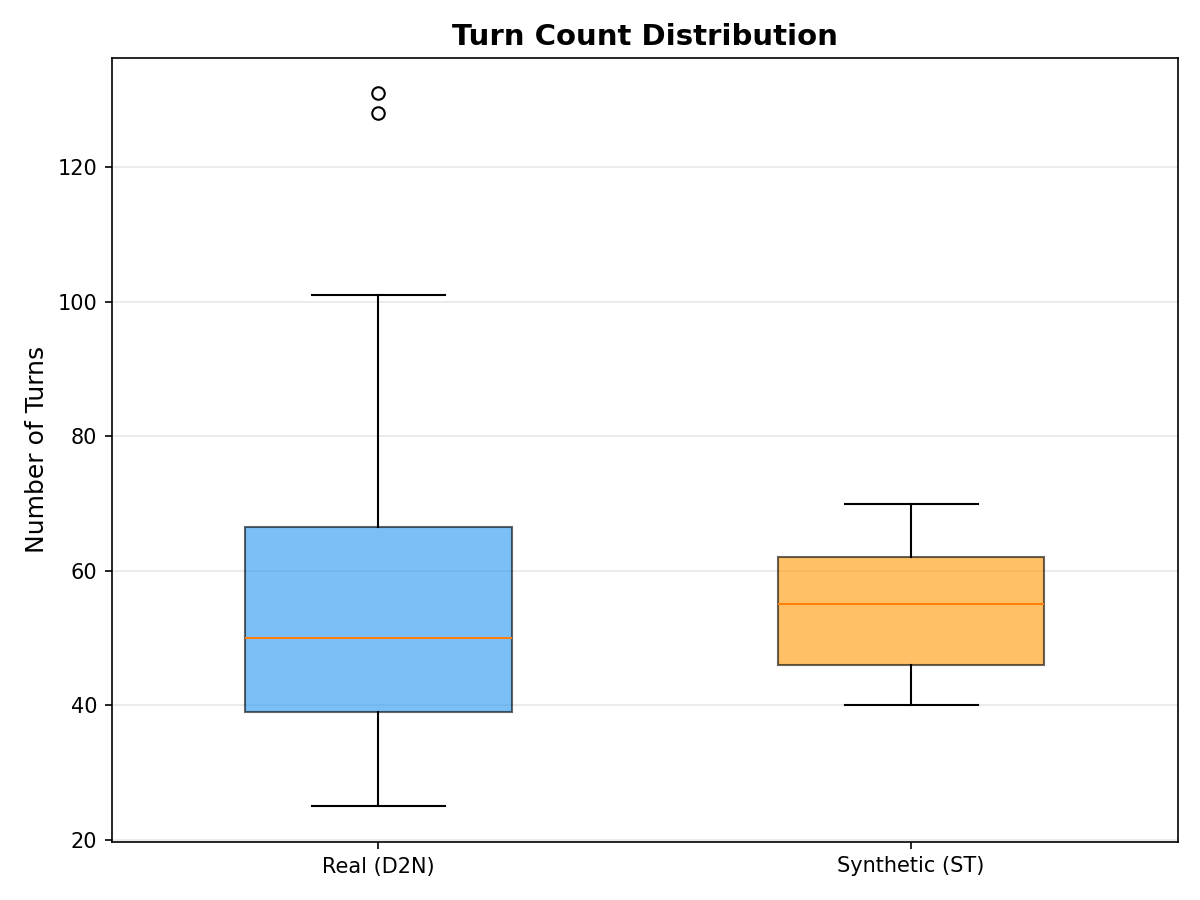}
 (c) Turn count distribution
 \end{minipage}
 \hfill
 \begin{minipage}[b]{0.48\textwidth}
 \centering
 \includegraphics[width=\textwidth]{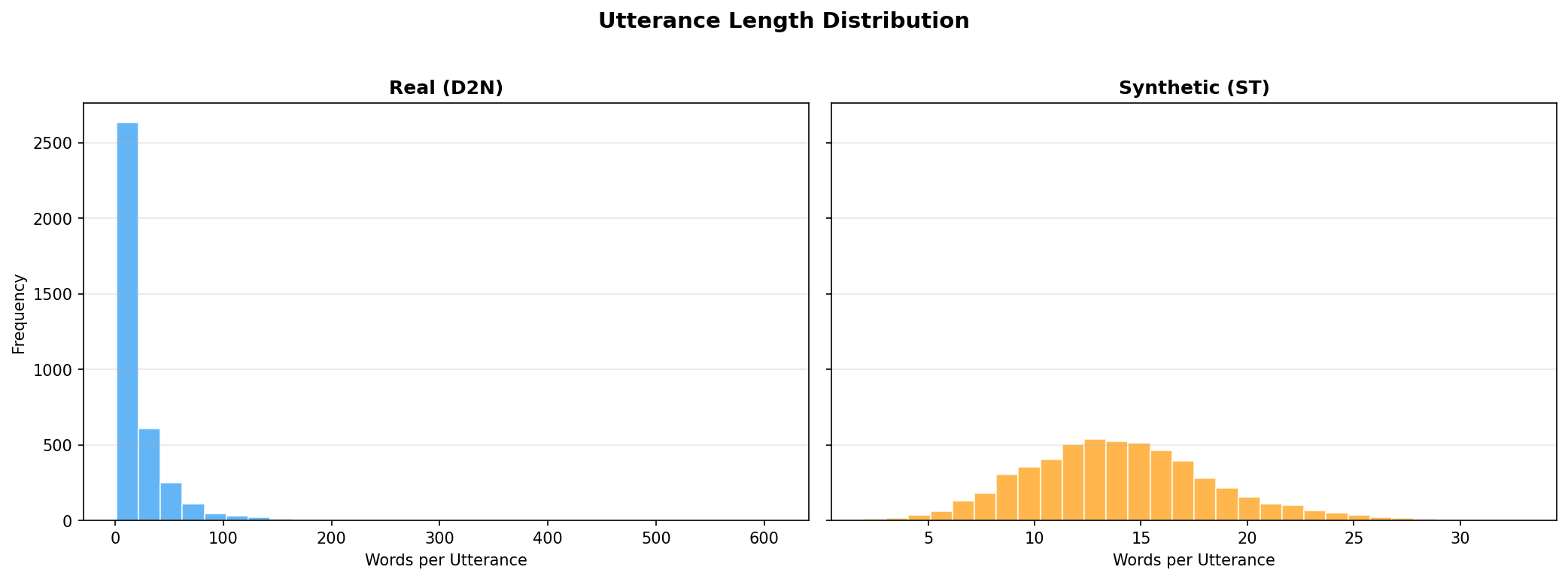}
 (d) Utterance length distribution
 \end{minipage}
 \caption{Synthetic (ST) vs.\ real (D2N) conversation comparison.
 (a)~Annotation radar; \texttt{question\_unanswered}
 exists only in synthetic data.
 (b)~Naturalness gap, primarily in filler frequency and
 short-response rate.
 (c--d)~Structural similarity in turn count but divergence
 in utterance length.}
 \label{fig:syn-quality}
\end{figure}

\paragraph{Annotation distribution}
Figure~\ref{fig:syn-quality}(a) overlays ten annotation metrics on a
radar plot.
Annotation density is higher in synthetic data (0.754 vs.\ 0.475
annotations per utterance), partly because the generator is instructed
to produce clinically dense scenarios, while multi-type utterances
are less frequent (5.3\% vs.\ 8.0\%).
Per-type proportions broadly align: \texttt{agenda\_item} is identical
at 6.6\%, \texttt{detail} is lower in synthetic data (36.4\% vs.\
46.9\%), and \texttt{question} is higher (40.8\% vs.\ 29.7\%),
consistent with the unanswered-question design objective.
Critically, the synthetic corpus contributes 2.7\%
\texttt{question\_unanswered} labels, entirely absent from the
real annotations, providing the sole training signal for this
category.

\paragraph{Naturalness gap}
Disfluency markers present the largest domain gap
(Figure~\ref{fig:syn-quality}b): ACI-BENCH conversations average
2.11 fillers per utterance versus 0.62 synthetically, and
29.4\% of ACI-BENCH patient turns are short responses ($\le$5 words)
compared to 1.0\%.
Self-corrections remain comparable (0.045 vs.\ 0.039 per
utterance).
These gaps are expected from LLM-generated text and represent a
known limitation; however, the primary role of this corpus is to
supply \texttt{question\_unanswered} exemplars rather than to
replicate surface-level disfluency patterns.

\paragraph{Structural fidelity}
Mean turn counts are closely matched (D2N 55.9 vs.\ ST 54.8),
though ACI-BENCH conversations show higher variance
($\sigma{=}23.0$ vs.\ $8.7$) and outliers exceeding 110 turns
(Figure~\ref{fig:syn-quality}c).
The main divergence is utterance length: ACI-BENCH transcripts
exhibit a heavy right-skew with physician turns reaching
$>$200 words, while synthetic turns concentrate in the
5--25 word range (Figure~\ref{fig:syn-quality}d), yielding a
lower length CV (1.82 vs.\ 0.30).
Lexical diversity is comparable: unique bigram ratios nearly
coincide (0.377 vs.\ 0.274) and global MATTR is modestly higher
in synthetic data (0.666 vs.\ 0.734), reflecting less repetitive
phrasing than spontaneous speech.

\section{Formal Agenda-Status Semantics}
\label{app:status-semantics}

For agenda $a$, let $D_t(a)$ be its associated details, $Q_t(a)$ its associated questions, and $R_t(a)$ its exact question-to-answer links at turn $t$. The agenda is \emph{addressed} once any evidence of engagement exists ($|D_t(a)| > 0$ or $|R_t(a)| > 0$), and \emph{fully addressed} when every question in $Q_t(a)$ has an answer link (or, when no questions exist, when at least one related detail exists). The derived per-agenda state is $z_t(a) \in \{\textsc{Unaddressed}, \textsc{Addressed}, \textsc{FullyAddressed}\}$, a deterministic function of recorded events and links.

\section{Evaluation Metrics}
\label{app:eval-metrics}

\textbf{C1} is scored by per-class precision, recall, and F1 over the eight output classes (six event types, \texttt{question\_unanswered}, \texttt{irrelevant}), macro-F1 over eight and over seven classes (excluding the near-empty \texttt{question\_unanswered}), and conditional summary quality (ROUGE-1/2/L, BERTScore F1) against machine-label references. The seven-class protocol is primary: \texttt{question\_unanswered} is defined encounter-wide, so it is not a causal per-utterance prediction target, and its natural support is zero. The eight-class score is reported for completeness. \textbf{C2} is scored by agenda-opening recall and delay, child parent-link accuracy (overall and given the annotated parent open), and resolution-state accuracy and balanced accuracy against manual labels. \textbf{C2q} is scored by balanced answerability accuracy, exact answer-utterance ID accuracy, answered/unanswered recall, and LLM verifier calls. \textbf{C3} is scored on summary-oriented, agenda-oriented, and efficiency axes. Agenda Completeness is the fraction of annotated agenda items for which at least one retained system summary reaches BERTScore F1 above 0.85 (DeBERTa-xlarge-MNLI backbone): a recall-style coverage measure over agenda items, distinct from the per-utterance detection F1 scores. Statistical reporting (conversation-level bootstrap intervals, paired policy comparisons, multiple seeds) accompanies the final tables.

\paragraph{Choice of reported C3 metrics.}
The C3 tables report four summarization metrics and six extraction metrics. Among the individual detection categories, we report Agenda Item, Detail, Question, and Irrelevant F1. Medication, Social-history, and Follow-up occur infrequently, making their individual F1 scores highly sensitive to a small number of predictions; their contributions are retained through Macro-F1, which averages performance across all detection categories.

\section{C3 Training and Evaluation Details}
\label{app:c3-experiment}
\paragraph{Training configuration.}
The C3 pairwise MLP is optimized with Adam using a learning rate of
$1\times10^{-3}$, a weight decay of $1\times10^{-4}$, and a batch size of
256. The model minimizes mean squared error between its predictions and the
attention-derived within-timestep percentile ranks. Training proceeds for up
to 100 epochs with early stopping based on validation loss using a patience
of 10 epochs. Training and validation examples are split by conversation
with random seed 0, preventing source--target pairs from the same conversation
from appearing in both splits.

\paragraph{Training data.}
The training set contains 23,409 source--target pairs. Each example pairs a
buffered source summary with the target summary generated at the current
timestep. Source and target summaries are encoded using normalized
\texttt{all-MiniLM-L6-v2} embeddings. The remaining auxiliary features encode
source position, recency, speaker identity, token count, medical-entity count,
and event type. The pairwise representation and attention-derived targets are
defined in Appendix~\ref{app:c3-supervision}.

\paragraph{Evaluation protocol.}
For extrinsic evaluation, C1 is held fixed while only the context-management
strategy is varied. We compare the learned policy with FIFO, sliding-window,
random, attention-based eviction, and an unlimited-buffer reference condition.
FIFO evicts the oldest summaries when the token budget is exceeded, whereas
the sliding-window strategy retains only the most recent fixed number of
summaries before enforcing the token budget. Random eviction assigns random
retention scores, and the attention-based strategy evicts summaries receiving
the lowest C1 attention at the current timestep.

All strategies are evaluated independently under
$B\in\{64,100,128,256\}$ on the same 120 held-out conversations using the
same frozen C1 checkpoint, \texttt{atlas-c1-v3-llama-3.2-3b}. Results for
all strategies at budgets 64 and 256 are reported in
Table~\ref{tab:c3_full_results}; the full four-budget grid is recorded in
the released CSV artifacts.

\section{Extended C2 Results}
\label{app:c2-extended}

 In the predicted-C1 integrated run, 6.5\% of 2{,}090 child events arrive before their annotated parent agenda has been opened and 17.1\% are mislinked despite an open parent (1{,}954 of 2{,}090 arrive after their parent is present and 1{,}596 link exactly; Figure~\ref{fig:c2-opening-linking}B). Separately, in reference-fed standalone C2, adding duplicate-root merging, topic-only semantic parent search, and active-agenda fallback to a base tracker raises non-null parent exact-ID accuracy from 0.837 (3{,}507/4{,}190) to 0.896 over all 207 conversations (non-null parent errors fall from 683 to 436) and from 0.830 to 0.886 on the 140 non-training conversations. The three mechanisms were introduced jointly, so we do not attribute the gain to any one of them. This gain comes at the cost of more over-linking when the annotated parent is null: null-abstention accuracy falls from 0.515 to 0.415, and across all 5{,}922 child events overall accuracy improves only from 0.743 to 0.755. Null abstention counts the 1{,}732 children whose annotated parent is null (5{,}922 total minus the 4{,}190 with a non-null parent) and scores the fraction the tracker also leaves unlinked. The tracker leaves a child unlinked only when no agenda node has been opened yet, so its abstentions are confined to events preceding the first agenda opening. The 1{,}732 include the 210 social-history events, which C2 stores without linking by design (\S 4.2) and therefore always abstains on. Excluding them, null-abstention accuracy is 0.334 (509/1{,}522). Nodes open as \emph{mentioned}, become \emph{discussed} once both speakers have contributed, and are marked \emph{resolved} when a follow-up event attaches. For reporting, nodes marked \emph{resolved} internally count as \emph{discussed}; the resulting two-state labels reach 0.903 balanced accuracy against manual labels.

\paragraph{Deterministic association rules.}
Agenda matching and child linking are argmax rules over existing nodes. An incoming topic first checks for an exact name match after case folding and punctuation stripping. Failing that, it is compared with every node by cosine similarity between topic embeddings, and the single highest-scoring node absorbs it when the score exceeds 0.85. Child events use the same argmax with a 0.25 floor. In both scans a later node replaces the running best only on a strictly higher score, so an exact score tie resolves to the earliest-created node. Node embeddings use the topic text alone, not accumulated children, so a node's match behavior does not drift as events attach. Merging folds the repeated topic mention into the existing node and re-activates it, so no second node is created and no existing links move. Two existing nodes are never merged. The most recently active node is the last node that was created, matched by a repeated topic, or assigned a child event, and this pointer is never cleared during a conversation.

\section{Extended C2q Routing Analyses}
\label{app:c2q-extended}

\paragraph{Deterministic routing order.}
The router examines the Top-2 candidates strictly in distance order and stops at the first acceptance. Each candidate is resolved completely before the next is examined: NLI acceptance at $s \geq \tau_A$, NLI rejection at $s \leq \tau_R$, and a binary verifier decision for scores inside the band. No tie between candidates can arise, since the farther candidate is examined only after the nearer one is rejected. NLI acceptance and verifier decisions cannot conflict on one candidate, since the verifier is consulted only for scores strictly inside the band. A question is reported unanswered when every retained candidate (at most two, possibly fewer) is rejected, when the window passes without an acceptance, or when the conversation ends.

\paragraph{Held-out statistical validation (2026-08-03).}
Frozen-cache rows for 140 non-training conversations (20 validation + 120 test; 67 excluded; 139 contributing; patient/physician clusters: 58/136) were rebuilt without re-inference. Paired conversation-cluster bootstrap uses 10{,}000 resamples (seed 42, percentile 95\% CIs; patient BA: 9{,}980 valid); exact two-sided McNemar uses six pairs per role/endpoint with within-family Holm correction. Exact-ID is answered-only ($n=89/1{,}203$).

Confidence--verifier exact-ID is nonsignificant (adjusted $p=.832/.220$ for patient/physician). This is a failure to detect a difference, not evidence of equivalence, since no equivalence margin was pre-specified. Confidence--NLI passes Holm for both endpoints/roles, but answerability McNemar tests question correctness, not balanced accuracy (BA): paired BA CIs include zero for both roles, whereas exact-ID CIs do not. Length--confidence BA CIs also include zero; McNemar instead favors confidence in correctness ($p=.0079/2.4\times10^{-15}$), not length's BA.

\begin{table}[t]
\centering
\small
\setlength{\tabcolsep}{5pt}
\caption{Held-out-140 bootstrap 95\% CIs (patient: $n=95$/58 clusters; physician: $n=1{,}219$/136). Exact ID is answered-only.}
\label{tab:c2q-stats-ci}
\begin{tabular}{lcc}
\toprule
Route & Balanced acc. & Exact ID (answered) \\
\midrule
\multicolumn{3}{l}{\emph{Patient questions}} \\
NLI only &.737 [.544,.863] &.640 [.525,.758] \\
Verifier only &.755 [.532,.935] &.798 [.700,.892] \\
Length routing &.803 [.750,.858] &.607 [.500,.716] \\
Confidence routing &.727 [.508,.910] &.775 [.692,.860] \\
\midrule
\multicolumn{3}{l}{\emph{Physician questions}} \\
NLI only &.655 [.528,.781] &.695 [.658,.730] \\
Verifier only &.680 [.552,.807] &.796 [.770,.821] \\
Length routing &.704 [.580,.820] &.728 [.698,.757] \\
Confidence routing &.683 [.557,.807] &.812 [.785,.839] \\
\bottomrule
\end{tabular}
\end{table}

\begin{table}[t]
\centering
\small
\setlength{\tabcolsep}{4pt}
\caption{Four-way routing on the 120 test conversations untouched by C1 model selection, under the frozen protocol of Table~\ref{tab:c2q-routing-ablation}, computed from the same fold-external NLI scores and verifier decisions.}
\label{tab:c2q-test120}
\begin{tabular}{lccccc}
\toprule
Route & Bal.\ acc. & Exact ID & Ans.\ rec. & Unans.\ rec. & Calls \\
\midrule
\multicolumn{6}{l}{\emph{Patient questions} ($n = 85$; 5 unanswered)} \\
NLI only & .713 & .625 & .625 & .800 & 0 \\
Verifier only & .719 & .787 & .838 & .600 & 106 \\
Length routing & .794 & .588 & .588 & 1.000 & 17 \\
Confidence routing & .694 & .775 & .787 & .600 & 19 \\
\midrule
\multicolumn{6}{l}{\emph{Physician questions} ($n = 1{,}024$; 16 unanswered)} \\
NLI only & .656 & .700 & .750 & .562 & 0 \\
Verifier only & .681 & .792 & .862 & .500 & 1{,}244 \\
Length routing & .705 & .732 & .785 & .625 & 459 \\
Confidence routing & .683 & .812 & .865 & .500 & 215 \\
\bottomrule
\end{tabular}
\end{table}

\paragraph{Error decomposition (held-out confidence routing).} On the held-out split, confidence routing misses 19 answered patient questions and 161 answered physician questions. Among questions linked as answered, 1 patient and 65 physician links select the wrong utterance ID. It also falsely links 2 of 6 unanswered patient questions and 8 of 16 unanswered physician questions.

\paragraph{Candidate ordering.} An archived four-way run with Top-2 candidates ranked by the HGB edge score leaves verifier-only routing essentially unchanged ($\leq 0.001$ on every metric) but shifts confidence routing. Distance order wins physician balanced accuracy 0.730 vs.\ 0.652; HGB reaches exact-ID 0.847 only by collapsing physician unanswered recall to 0.414, while distance order concedes little on the patient side (balanced 0.800 vs.\ 0.816).

\section{Full C3 Policy Results}
\label{app:c3-extended}

\paragraph{Paired uncertainty.} Learned-versus-heuristic differences are assessed with a paired conversation-cluster percentile bootstrap (10{,}000 resamples over the 120 test conversations; 115 for Agenda Completeness, which is undefined for conversations without annotated agenda items) and two-sided Wilcoxon signed-rank tests with Holm correction across the 200 prespecified learned-versus-baseline tests. Table~\ref{tab:c3-paired} reports learned minus FIFO at budgets 64 and 256 (FIFO and Sliding coincide at 64). No difference survives correction at either budget, and the only raw $p < 0.05$ values (ROUGE-2 and BERTScore at 64; Detail F1 versus Sliding at 256) do not. Per-conversation means differ slightly from the pooled values in Table~\ref{tab:c3_full_results}.

\begin{table}[t]
\centering
\small
\caption{Learned minus FIFO, per-conversation mean difference with paired conversation-cluster bootstrap 95\% CIs (10{,}000 resamples). No difference is significant after Holm correction.}
\label{tab:c3-paired}
\begin{tabular}{lcc}
\toprule
Metric & $B = 64$ & $B = 256$ \\
\midrule
ROUGE-1 & $+0.004$ $[-0.001, +0.008]$ & $+0.001$ $[-0.002, +0.003]$ \\
ROUGE-2 & $+0.006$ $[+0.001, +0.012]$ & $+0.000$ $[-0.002, +0.003]$ \\
ROUGE-L & $+0.004$ $[-0.001, +0.009]$ & $+0.000$ $[-0.002, +0.003]$ \\
BERTScore & $+0.002$ $[-0.001, +0.004]$ & $+0.000$ $[-0.001, +0.001]$ \\
Agenda Completeness & $+0.015$ $[-0.010, +0.042]$ & $-0.000$ $[-0.013, +0.012]$ \\
Agenda Item F1 & $-0.020$ $[-0.040, -0.000]$ & $-0.003$ $[-0.015, +0.011]$ \\
Detail F1 & $+0.003$ $[-0.008, +0.014]$ & $-0.002$ $[-0.008, +0.003]$ \\
Question F1 & $-0.006$ $[-0.016, +0.005]$ & $-0.002$ $[-0.006, +0.003]$ \\
Irrelevant F1 & $-0.004$ $[-0.011, +0.004]$ & $-0.000$ $[-0.004, +0.003]$ \\
Macro F1 & $-0.005$ $[-0.013, +0.002]$ & $-0.001$ $[-0.006, +0.003]$ \\
\bottomrule
\end{tabular}
\end{table}

\begin{table*}[t]
\centering
\scriptsize
\setlength{\tabcolsep}{2pt}
\caption{Extrinsic evaluation results across context-selection policies at
token budgets 64 and 256; the full four-budget grid (including 100 and 128)
is recorded in the released CSV artifacts. Bold values indicate the best result among the five
budget-constrained policies at each budget. The no-eviction condition retains
the full buffer and is therefore not included when determining the best
budget-constrained result. AC denotes Agenda Completeness, AI denotes Agenda
Item F1, and Macro denotes Macro-Average F1.}
\label{tab:c3_full_results}
\resizebox{\textwidth}{!}{
\begin{tabular}{c l cccc c ccccc}
\toprule
$B$ & Policy
& R-1 & R-2 & R-L & BERT
& AC
& AI F1 & Detail F1 & Question F1 & Irrelevant F1 & Macro F1 \\
\midrule

\multirow{6}{*}{64}
& Random
& 0.6849 & 0.4896 & 0.6589 & 0.8700
& 0.4922 & 0.4980 & 0.7272 & \textbf{0.7835} & 0.7547 & 0.4842 \\

& FIFO
& 0.6862 & 0.4875 & 0.6602 & 0.8711
& 0.5016 & \textbf{0.5148} & 0.7475 & 0.7769
& \textbf{0.7678} & \textbf{0.4903} \\

& Sliding
& 0.6862 & 0.4875 & 0.6602 & 0.8711
& 0.5016 & \textbf{0.5148} & 0.7475 & 0.7769
& \textbf{0.7678} & \textbf{0.4903} \\

& Attention
& 0.6861 & 0.4904 & 0.6602 & 0.8706
& 0.4878 & 0.5131 & 0.7438 & 0.7779 & 0.7648 & 0.4881 \\

& Learned
& \textbf{0.6870} & \textbf{0.4931} & \textbf{0.6620}
& \textbf{0.8714} & \textbf{0.5186}
& 0.4886 & \textbf{0.7488} & 0.7761 & 0.7613 & 0.4871 \\

& No eviction
& 0.6928 & 0.4994 & 0.6676 & 0.8734
& 0.4787 & 0.4931 & 0.7192 & 0.7611 & 0.7701 & 0.4855 \\

\midrule
\multirow{6}{*}{256}
& Random
& 0.6933 & 0.5002 & 0.6683 & 0.8737
& 0.4859 & 0.4886 & 0.7197 & 0.7601 & 0.7694 & 0.4839 \\

& FIFO
& 0.6937 & 0.5000 & 0.6690 & 0.8742
& 0.4842 & 0.4841 & 0.7203 & 0.7618 & 0.7708 & 0.4852 \\

& Sliding
& 0.6919 & 0.4966 & 0.6677 & 0.8732
& \textbf{0.5059} & \textbf{0.4923} & \textbf{0.7259}
& \textbf{0.7688} & \textbf{0.7737} & \textbf{0.4853} \\

& Attention
& 0.6944 & 0.5006 & 0.6693 & 0.8741
& 0.4816 & 0.4833 & 0.7175 & 0.7640 & 0.7682 & 0.4846 \\

& Learned
& \textbf{0.6947} & \textbf{0.5016} & \textbf{0.6700}
& \textbf{0.8744} & 0.4809
& 0.4837 & 0.7194 & 0.7634 & 0.7699 & 0.4826 \\

& No eviction
& 0.6928 & 0.4994 & 0.6676 & 0.8734
& 0.4787 & 0.4931 & 0.7192 & 0.7611 & 0.7701 & 0.4855 \\

\bottomrule
\end{tabular}
}
\end{table*}

\section{Verifier Route Analysis: Full Accounting}
\label{app:route-audit}

Across the 43 questions labeled unanswered (14 patient / 29 physician), human review identifies 18 off-target replies, 14 counter-questions, 3 backchannels, 1 deferral, and 7 other non-answers; all 43 rows are labeled. The validation-selected NLI-only policy abstains correctly on 34 and the confidence-routing cascade on 27: the transition rescues 2 patient rows and regresses 9 physician rows. The verifier itself rejects what it is shown (12 rows terminate as direct verifier-NO abstentions), but the confidence band directs rows around it: 9 rows are accepted directly on high NLI similarity without verification, and 7 receive an incorrect verifier YES. Regenerating the analysis with the human-reviewed labels (2026-07-28) leaves every aggregate count unchanged and yields the per-type accounting: the 2 rescued rows are patient counter-questions; the 9 regressions are physician-side (4 off-target, 1 counter-question, 4 other); the 9 direct NLI acceptances split 4 off-target / 3 counter-question / 2 other; and the 7 incorrect verifier accepts split 4 off-target / 1 counter-question / 2 other. These are policy-level comparisons, not a verifier-only causal effect, since the compared policies also differ in thresholds.

\paragraph{Role of the lookahead bound.} Resolving a question after $K$ opposite-speaker utterances means unansweredness is decided during the visit, when circling back is still possible, rather than only in retrospect, and each linking decision costs a fixed number of candidate comparisons (\S 3).

\paragraph{Beyond the frozen window.} Within the window, most annotated answers arrive in the utterance immediately after the question. A full-transcript review extends the answer search past lookahead 4 for the 43 labeled-unanswered questions. Ten of the 14 patient questions and 6 of the 29 physician questions receive an answer later in the encounter, at distances up to 90 utterances. The lookahead-4 labels are therefore window-relative: they mark questions whose answers a bounded streaming linker cannot reach in time, and 4 patient and 23 physician questions receive no answer anywhere in the transcript.

\paragraph{Statistical notes.}
The unanswered denominators are small, so we report exact uncertainty for the key rates (Wilson 95\% intervals): patient unanswered recall $11/14 = 0.786$ $[0.524, 0.924]$; physician unanswered recall $17/29 = 0.586$ $[0.407, 0.745]$; NLI-only correct abstentions $34/43 = 0.791$ $[0.648, 0.886]$; cascade correct abstentions $27/43 = 0.628$ $[0.479, 0.756]$. Treating the policy transition as paired decisions over the same 43 questions (2 rescued vs.\ 9 regressed discordant rows), an exact McNemar test gives two-sided $p = 0.065$: the abstention difference between NLI-only and confidence routing is not statistically significant at $\alpha = 0.05$ on this denominator, consistent with reporting unanswered recall as preliminary.

\section{BERTScore Hindsight versus Attention Supervision: Formulations and Full Results}
\label{app:c3-supervision}

Table~\ref{tab:c3-supervision-table} compares two complete C3 policy designs.
BERT-396 is the original source-only policy trained with binary hindsight
labels based on the maximum future BERTScore, whereas Attn-780 is the
proposed source--target pairwise policy trained with within-timestep
attention percentile ranks. Both policies are evaluated on the same
120-conversation test set using the same frozen C1 model
(\texttt{atlas-c1-v3-llama-3.2-3b}); only the context-selection policy
differs.

\paragraph{Policy formulations.}
BERT-396 scores each buffered source summary $s_i$ from its 384-dimensional embedding concatenated with 12 auxiliary features encoding source position, recency, speaker, token count, medical-entity count, and event type; it is trained on a binary hindsight target that marks $s_i$ relevant when its BERTScore against at least one future summary exceeds 0.75. Attn-780 additionally concatenates the embedding of the target summary $s_t$ generated at the current timestep (780 dimensions in total), and its pairwise MLP predicts the source summary's attention-derived within-timestep percentile rank. The attention contribution is averaged over generated output positions, heads, and layers, summed over the summary's tokens, and normalized across the buffered summaries at the same timestep before conversion to the percentile rank. Ranks are used because the eviction decision depends on the relative ordering of the summaries available at the same timestep, whereas raw attention shares sum to one within each buffer and therefore vary systematically with buffer size.

\begin{table*}[t]
\centering
\caption{Comparison of hindsight- and attention-supervised C3 policies on the
120-conversation test set. Bold indicates the better result at the same
budget. BERT-396 uses binary BERTScore-0.75 hindsight labels, whereas
Attn-780 uses within-timestep attention percentile ranks.}
\label{tab:c3-supervision-table}

\footnotesize
\setlength{\tabcolsep}{4pt}
\renewcommand{\arraystretch}{1.1}

\begin{tabular}{lcrrrrrrrrrr}
\toprule
Policy & Budget & R-1 & R-2 & R-L & BERT & AC & AI-F1 &
D-F1 & Q-F1 & I-F1 & Macro-F1 \\
\midrule

BERT-396 & 128
& 0.6890 & 0.4938 & 0.6638 & 0.8720
& 0.4936 & 0.4805 & 0.7159 & 0.7584 & 0.7560 & 0.4794 \\

Attn-780 & 128
& \textbf{0.6898} & \textbf{0.4941} & \textbf{0.6650}
& \textbf{0.8724} & \textbf{0.4983} & \textbf{0.4969}
& \textbf{0.7331} & \textbf{0.7659} & \textbf{0.7738}
& \textbf{0.4861} \\
\midrule

BERT-396 & 256
& 0.6940 & 0.5009 & 0.6695 & 0.8738
& \textbf{0.5023} & \textbf{0.4843}
& 0.7152 & 0.7632 & 0.7669 & 0.4815 \\

Attn-780 & 256
& \textbf{0.6947} & \textbf{0.5016} & \textbf{0.6700}
& \textbf{0.8744} & 0.4809 & 0.4837
& \textbf{0.7194} & \textbf{0.7634} & \textbf{0.7699}
& \textbf{0.4826} \\

\bottomrule
\end{tabular}

\smallskip
\parbox{\textwidth}{\footnotesize
AC: Agenda Completeness; AI-F1: Agenda Item F1;
D-F1: Detail F1; Q-F1: Question F1;
I-F1: Irrelevant F1.}
\end{table*}

\section{Patient--Provider Conversation Dynamics: Extended Analysis}
\label{app:dynamics}

The patterns below describe the constructed ACI-BENCH dialogues (\S 5), not recorded visits. The encounter is physician-driven (\S 3): physician questions operate as history-taking machinery (asked and answered within a turn or two almost without exception), while patient questions are rare, resolve more slowly, and have a higher observed unanswered rate in the frozen lookahead-4 annotations (7.1\% versus 1.3\%).

The failure modes are asymmetric in an informative way. When a physician's question fails, the patient has usually \emph{tried} to answer: the reply is topically adjacent but off-target, cooperative but imprecise (15 of 29 reviewed physician non-answers are off-target, versus 3 of 14 on the patient side; the physician asks for a precise clinical attribute and receives approximate lay information, as when a request for daily glucose readings is answered with ``pretty good''). When a patient's question fails, the physician has usually \emph{not} tried: the question is met with a counter-question, a backchannel, or a deferral that goes unresolved within the streaming window. A plausible reading is floor control: patients answer when asked, even imperfectly, while physicians manage the visit's agenda and defer, and deferred items then compete with everything else in a time-limited encounter.

These dynamics carry design consequences. High-similarity non-answers concentrate on the physician side, and they remain the binding failure mode: the route analysis (Appendix~\ref{app:route-audit}) shows the confidence band accepts a share of them outright on similarity alone and the verifier wrongly accepts others, so confidence routing trades physician unanswered recall for answered-side accuracy rather than eliminating the failure. Deflections are usually low-similarity and rejected upstream; the cascade's clearest abstention gains (its only rescued rows) are patient counter-questions, so on the patient side calibrated abstention is both the binding constraint and where the design helps most. They also locate the system's value: physician questions largely resolve themselves, so an agenda tracker changes outcomes chiefly by protecting the patient's side of the conversation. We note the caveat that these are observational regularities of one ACI-BENCH-derived corpus of primary-care-style encounters; the asymmetries may shift across specialties, settings, and visit types, and nothing here supports a causal reading.

\section{Frontier-Model Answer-Removal Sensitivity Analysis}
\label{app:answer-removal}

\begin{table}[t]
\centering
\small
\setlength{\tabcolsep}{5pt}
\caption{Results after removing the reference answer (lookahead = 4). Values are n/N (\%). In the physician removal row, the second percentage excludes cases in which the model selected a physician utterance.}
\label{tab:answer-removal-analysis}
\begin{tabular}{lcc}
\toprule
Measure & GPT-5.5 & \shortstack{Claude\\Opus 4.8} \\
\midrule
\shortstack[l]{Reference answer selected\\(answered rows)} & 2{,}180/2{,}232 (97.7\%) & 2{,}174/2{,}232 (97.4\%) \\
\shortstack[l]{Unanswered recall\\(physician)} & 18/29 (62.1\%) & 19/29 (65.5\%) \\
\shortstack[l]{Selected after removal\\(physician)} & 429/2{,}232 (19.2\%; 14.3\%) & 360/2{,}232 (16.1\%; 12.5\%) \\
\shortstack[l]{Selected after removal\\(patient)} & 8/183 (4.4\%) & 10/183 (5.5\%) \\
\bottomrule
\end{tabular}
\end{table}

In the physician-question ablation (Table~\ref{tab:c2q-routing-ablation}), verifier-only (Agenda\_LLM-only) routing raises exact-ID accuracy and answered recall relative to NLI-only routing, but lowers unanswered recall and balanced accuracy. For the additional comparison in Table~\ref{tab:answer-removal-analysis}, we count whether each model selects a frozen reference answer when one is present, reuse unanswered recall for the 29 naturally unanswered physician questions. We then remove every frozen reference answer utterance from paired answered windows and count how often the model still selects another utterance. Both models usually select the frozen reference answer when it is present, but physician unanswered recall remains 62--66\%. After removal, they still select another utterance in 16--19\% of physician windows and 4--5\% of patient windows. The altered windows were not independently re-annotated, so this is a sensitivity analysis rather than additional unanswerable annotations. The pattern agrees with prior abstention and evidence-replacement evaluations \citep{madhusudhan2025abstention,lavi2026unanswerability} and supports confidence routing that limits LLM verification to uncertain cases.

\section{Extended Results and Reproducibility}
\label{app:extended-results}

\begin{table}[t]
\centering
\small
\caption{C1 macro-F1 across training generations on the fixed evaluation pool ($n = 7{,}735$). The 7-class score excludes the near-empty \texttt{question\_unanswered} class.}
\label{tab:c1-generations}
\begin{tabular}{lcc}
\toprule
Model & 7-class & 8-class \\
\midrule
Zero-shot & 0.212 & 0.186 \\
C1-v2 (QLoRA) & 0.676 & 0.592 \\
C1-v3 (C1-v2 + synthetic) & \textbf{0.717} & \textbf{0.628} \\
\bottomrule
\end{tabular}
\end{table}

\paragraph{C1 summary quality.} On correctly detected events, the fine-tuned model's one-sentence summaries score ROUGE-1~\citep{lin2004rouge} 0.662 and BERTScore F1 0.862 on machine-label references ($n = 449$).

\paragraph{C1 recipe deltas.} Relative to C1-v2, the C1-v3 recipe raises 7-class macro-F1 from 0.676 to 0.717 on the fixed 7,735-utterance evaluation pool. The gain concentrates in medication ($+0.225$) and agenda item ($+0.087$) while the remaining types are flat or slightly down: a subset-driven shift rather than a uniform one.

\paragraph{Split integrity and frozen C2q protocol.} After alias normalization, the 207 challenge conversations correspond to 207 distinct encounter families, and a post-hoc check found no family crossings in the 67/20/120 train/validation/test split. All C2q evaluations are five-fold encounter-family cross-fitted (seed 42, zero family and zero conversation overlap), reported metrics exclude upstream C1 predictions, and the routing thresholds were fixed in advance and never tuned on scored rows. The full 684-row threshold-band sweep, the per-class zero-shot scores plotted in Figure~\ref{fig:c1-zeroshot}, and the six-policy $\times$ four-budget context grids summarized in \S 7.4 are recorded as CSV artifacts with manifests recording code revision, model revisions, annotation hashes, and fold assignments.

\paragraph{Evaluation populations.} Table~\ref{tab:eval-populations} lists, for each reported result, the conversation set, the C1 input condition, and whether the 20 validation conversations used for C1 model selection are included. Scoring C2q on the 120 conversations untouched by C1 selection leaves exact-ID accuracy unchanged (Table~\ref{tab:c2q-test120}).

\begin{table}[t]
\centering
\small
\caption{Evaluation populations by result.}
\label{tab:eval-populations}
\begin{tabular}{llll}
\toprule
Result & Conversations & C1 input & Model-selection data \\
\midrule
C1 extraction (\S 7.1) & 140 (7{,}735 utterances) & predicted & 20 validation included \\
C2 association (\S 7.2) & 207 & reference & included \\
C2q routing (Table~\ref{tab:c2q-routing-ablation}) & 140 & reference roots & 20 validation included \\
C2q routing (Table~\ref{tab:c2q-test120}) & 120 & reference roots & excluded \\
C3 policies (\S 7.4) & 120 test & predicted, C1 fixed & excluded \\
End-to-end (Table~\ref{tab:endtoend}) & 140 & reference and predicted & 20 validation included \\
Integrated run (\S 7.5) & 207 & predicted & included (and training) \\
\bottomrule
\end{tabular}
\end{table}

\paragraph{Table~\ref{tab:endtoend} caveats.} Columns: Status is status macro-F1, Link is parent-linking accuracy, First is first-mention accuracy, and Pat./Phys.\ are balanced answerability for patient and physician questions. Error attribution under reference C1: 59 of 75 wrong statuses (79\%) trace to a wrong or missing answer link, 15 to a wrong parent, and none to missed openings. The balanced-answerability columns use the plate-restricted denominators of 95 patient and 1{,}219 physician questions, and the status macro-F1 is computed on a strict 144-node subset described below. The First column is raw first-mention accuracy over an imbalanced label set (4{,}286 true / 87 false); the corresponding balanced accuracies are 0.580, 0.338, and 0.375 for the three rows. The bounded budget is nominal: a single summary longer than 64 tokens is retained rather than truncated (16 reference / 20 predicted turns exceed it, at most 87 / 110 tokens). The held-out plate contains 280 agenda nodes: every \texttt{agenda\_item} annotation in the 140 held-out conversations, with multiple agenda items on one utterance counted separately. Sixteen nodes are excluded because their reference status cannot be determined unambiguously (multi-node parent ambiguity or questions labeled Exclude), leaving a strict pool of 264; 144 of these (54.5\%, skewed 128/15/1 toward fully-addressed) have a determinate status under all four combinations of C1 input and context, and the other 120 are indeterminate in at least one condition through an ambiguous predicted agenda identifier or a generated or out-of-plate question with no corresponding C2q prediction. Promoting the status F1 to a primary result requires the child-to-agenda sidecar (or an approved exclusion policy), C2q rows for predicted false-positive questions, and row-level frozen-protocol predictions; no GPU re-run is needed.

\section{Implementation Details}
\label{app:implementation}

C1 fine-tunes Llama-3.2-3B-Instruct with 4-bit QLoRA (rank 16, learning rate $2\times10^{-4}$, seed 42), selected by the sweep of Figure~\ref{fig:c1-sweep}: three learning rates $\{5\times10^{-5}, 1\times10^{-4}, 2\times10^{-4}\}$ crossed with two adapter ranks $\{16, 32\}$, each trained for four epochs with per-epoch checkpoints. Training data combines the 67 real training conversations (3{,}743 rows) with 100 synthetic conversations (5{,}478 rows) into a 9{,}221-row base, expanded to 16{,}436 examples by three augmentations: eightfold replication of the 369 multi-label utterances ($+2{,}583$), context-erased copies ($+2{,}056$), and supplementation of \texttt{irrelevant} rows to a fixed 64.2\% ratio ($+2{,}576$). Training uses the paged 8-bit AdamW optimizer with a cosine learning-rate schedule (warmup ratio 0.03), weight decay 0.01, per-device batch size 4 with gradient accumulation 4 (effective batch size 16), maximum sequence length 2{,}048, gradient checkpointing, no sequence packing, and a completion-only loss that masks prompt tokens. LoRA adapters (alpha 32, dropout 0.1, no bias terms) attach to the \texttt{q\_proj}, \texttt{k\_proj}, \texttt{v\_proj}, \texttt{o\_proj}, \texttt{gate\_proj}, \texttt{up\_proj}, and \texttt{down\_proj} projections, and quantization is NF4 with double quantization and bfloat16 compute. Inference decodes greedily (sampling disabled) in bfloat16 with a cap of 256 new tokens and EOS-token padding, and generation stops at the EOS token or the cap. The C2q NLI scorer is the \texttt{cross-encoder/nli-MiniLM2-L6-H768} cross-encoder, and the yes/no verifier reuses the frozen C1-v3 weights. C3 embeds summaries with the frozen \texttt{all-MiniLM-L6-v2} encoder~\citep{wang2020minilm} ($L_2$-normalized, 384-dimensional per summary) and tags entities with scispaCy~\citep{neumann-etal-2019-scispacy} (\texttt{en\_core\_sci\_sm}, v0.5.4). Within its 780-dimensional pairwise feature vector, position and recency are defined as $p_i = i/256$ and $r_{i,t} = (t-i)/t$, where $i$ is the source-summary timestep and $t$ the current timestep; the fixed denominator for position prevents it from being algebraically redundant with recency. The scorer is a $780$--$128$--$64$--$1$ MLP with ReLU activations, trained with mean squared error to predict the within-timestep attention percentile rank. Training uses Adam with learning rate $1\times10^{-3}$, weight decay $1\times10^{-4}$, and batch size 256, for up to 100 epochs with early stopping on validation mean squared error, with patience 10 and the best checkpoint restored, on 23{,}409 source--target pairs split into training and validation at the conversation level to prevent leakage. The remaining auxiliary features are a binary speaker flag (1 for patient), a token-count approximation of the source summary (character count divided by four, floored at one, matching the training featurization), the scispaCy entity count of the summary, and a seven-way event-type one-hot, completing the 12 features that follow the two summary embeddings. Component evaluations ran on single consumer GPUs (RTX 4090 / A40); the end-to-end error analysis and streaming-trace run used an NVIDIA RTX PRO 6000 Blackwell server (97.9\,GB; driver 580.159.03) with Python 3.12.3, PyTorch 2.8.0+cu128, and Transformers 5.1.0. The local latency profile reported in \S 7.5 was measured separately on a 24-GB Apple M4 Pro with all components running locally; model loading and warm-up were excluded. Prompt templates for annotation, synthetic generation, and verification are included in the dataset release.

\end{document}